%% file: main.tex
\PassOptionsToPackage{hyperfootnotes=false}{hyperref}
\RequirePackage{float}
\documentclass[a4paper,fleqn]{cas-dc}

\usepackage{graphicx}
\usepackage{url}
\usepackage[english]{babel}
\usepackage{csquotes}
\usepackage{microtype}
\usepackage[backend=biber,style=apa,natbib=true]{biblatex}
\usepackage{algorithm}
\usepackage{algorithmic}
\usepackage{booktabs}
\usepackage{tabularx}
\usepackage{placeins}
\usepackage{amsmath}
\usepackage{amssymb}
\usepackage{amsthm}
\theoremstyle{plain}
\newtheorem{definition}{Definition}
\newtheorem{theorem}{Theorem}
\newtheorem{lemma}{Lemma}
\newtheorem{proposition}{Proposition}

\theoremstyle{definition}

\newcommand{\E}{\mathbb{E}}
\newcommand{\R}{\mathbb{R}}

\newcommand{\calM}{\mathcal{M}}
\newcommand{\calP}{\mathcal{P}}
\newcommand{\dote}{\doteq}

\newcommand{\kldiv}{\bar{D}_{\mathrm{KL}}}
\DeclareMathOperator*{\argmax}{arg\,max}

\DeclareMathOperator{\Proj}{Proj}
\newcommand{\eps}{\epsilon}

\shorttitle{BAR-CPO for Safe Reinforcement Learning}
\shortauthors{W. Wang and Y. Ni}
\ExplSyntaxOn
\bool_gset_true:N \g_stm_nologo_bool
\cs_set:Npn \__first_footerline: { }
\NewCommandCopy \preprintPrintOrcid \printorcid
\RenewDocumentCommand \printorcid { }
  { \seq_if_empty:NF \g_stm_orcid_seq { \preprintPrintOrcid } }
\RenewDocumentCommand \processAffNum { m }
  { \seq_set_from_clist:Nn \l_affmk_seq { #1 } }
\ExplSyntaxOff

\begin{document}

\title[mode=title]{Constrained Policy Optimization with~Boundary~Approach~Rate~Control}

\author[1]{Wenyuan Wang}
\ead{1120250338@mail.nankai.edu.cn}
\author[1]{Yuanhua Ni}
\cormark[1]
\ead{yhni@nankai.edu.cn}
\address{\textsuperscript{1}Nankai University, Tianjin, China}
\cortext[1]{Corresponding author.}

\begin{abstract}
Balancing performance improvement and safety preservation is a fundamental challenge in constrained reinforcement learning. Many existing methods regulate this trade-off indirectly through penalties, dual variables, or adjustments to policy gradients. We approach this challenge by first determining how safe the next policy should be and then maximizing reward subject to this safety target. Our key observation is that a fixed cost limit may allow a safe policy to exhaust its remaining safety margin in a single update, while requiring an unsafe policy to achieve a cost reduction beyond what a local update can attain. Motivated by this observation, we propose Constrained Policy Optimization with Boundary Approach Rate Control (BAR-CPO), which dynamically adjusts the cost threshold according to the current policy's safety margin. BAR-CPO conservatively preserves safety margin against approximation errors when the policy is safe and encourages rapid, feasible recovery while retaining room for reward optimization when the policy is unsafe. We derive a lower bound on the updated policy's safety margin and characterize the feasibility of recovery targets within a trust region. Experiments on continuous-control benchmarks demonstrate that BAR-CPO achieves competitive rewards while reducing cumulative constraint violation across different cost limits. Ablation studies further show that preserving more safety margin and requiring faster recovery improve training safety as expected. Compared with gradually increasing the cost threshold according to training progress, adapting it to the current policy generally leads to faster reward improvement during early training.
\end{abstract}


% CAS places the typeset keyword panel in a zero-width overlay.
\ExplSyntaxOn
\box_set_wd:Nn \g_stm_key_box { 0pt }
\ExplSyntaxOff
\maketitle
\hypersetup{pdfauthor={Wenyuan Wang and Yuanhua Ni},pdfsubject={Safe reinforcement learning},pdftitle={Constrained Policy Optimization with Boundary Approach Rate Control}}

\section{Introduction}

Reinforcement learning (RL) has shown considerable promise in applications such as robotic control and autonomous driving \citep{Ibarz2021,Kiran2022}, where improving task performance must be accompanied by maintaining safety. A common formulation is the constrained Markov decision process (CMDP), in which an agent maximizes its expected cumulative reward subject to a prescribed cost limit \citep{Altman1999}. In many applications, safety is also important throughout the learning process. For example, a mobile robot may eventually learn to navigate efficiently while avoiding obstacles, yet experience numerous collisions before acquiring this behavior. Balancing reward improvement and safety preservation throughout policy optimization therefore remains a fundamental challenge in safe RL \citep{Garcia2015,Gu2024b}.

Existing methods address this challenge from various perspectives, including adjusting Lagrange multipliers, imposing penalties on constraint violations, and coordinating reward and cost gradients \citep{Stooke2020,Zhang2022,Gu2024a}. These approaches regulate the trade-off between reward and safety through the optimization process. An alternative perspective is to first determine how safe the next policy should be and then maximize reward subject to this safety target. Constrained Policy Optimization (CPO) \citep{Achiam2017} embodies this idea by requiring the next policy to satisfy the prescribed cost limit within a trust region. This raises a natural question. \textcolor{black}{\textbf{Is the cost limit specified by the task always an appropriate safety target for a single policy update?}}

Consider a task with a cost limit of 25. Suppose that the current policy has a cost of 20, leaving a safety margin of 5. If the step that maximizes reward within the trust region is predicted to increase the cost to 24, it satisfies the local cost constraint and can be proposed without adjustment. However, this step consumes most of the available safety margin. Since policy optimization relies on approximate estimates of cost changes, even a modest underestimation may cause the updated policy to violate the constraint. Setting a more conservative cost threshold of 22 for this update would leave at least 3 units of predicted safety margin and encourage the optimizer to seek reward improvement among steps with smaller cost increases (Figure~\ref{fig:safe-rate}). Importantly, this additional protection can be obtained without reducing the trust-region radius.

Now consider an unsafe policy with a cost of 33. Satisfying the same cost limit requires a reduction of 8. If the largest predicted cost reduction attainable within the trust region is only 5, no feasible step can satisfy this requirement. A common response is to devote the entire update to minimizing cost, as in the recovery procedure of CPO. However, a slightly less demanding recovery target can make a considerable difference. For example, setting the threshold to 28.2 requires a cost reduction of 4.8, retaining 96\% of the maximum attainable reduction while allowing the optimizer to choose among multiple feasible steps according to their predicted rewards (Figure~\ref{fig:unsafe-recovery}). This consideration is particularly important when the initial policy is far from safe or the task imposes a stringent cost limit, as repeated cost-only updates may substantially hinder reward improvement.

These examples suggest that the safety target for a local policy update should depend on both the current policy's cost and the task's cost limit. Motivated by this observation, we propose \textbf{Constrained Policy Optimization with Boundary Approach Rate Control (BAR-CPO)}. We introduce a discrete barrier condition that determines a moving cost threshold between the current cost and the prescribed limit. The boundary approach rate controls how far this threshold moves toward the safety boundary at each update. For a safe policy, a conservative rate preserves more safety margin against approximation errors. For an unsafe policy, a large but feasible rate encourages rapid recovery while preserving room for reward optimization. From this perspective, CPO corresponds to the fastest approach to the boundary permitted by our formulation.

Moving safety thresholds and incremental recovery have also attracted increasing attention in recent research \citep{Pan2026OSAPS,Mattick2026,Wagner2025}. BAR-CPO brings these two ideas together by explicitly determining how much safety margin an update may consume or how much of an existing violation it should correct. Since policies at the same stage of training can have substantially different costs, we use feedback from the current policy to determine the appropriate threshold for each update.

The main contributions of this work are summarized as follows.
\begin{itemize}
    \item \textbf{A unified formulation of safety preservation and recovery.} We formulate the safety requirement for each policy update through a boundary approach rate and establish its equivalence to a moving cost threshold. We derive a lower bound on the safety margin of the updated policy that reveals how the retained margin can compensate for surrogate approximation errors.
    \item \textbf{Interpretable and feasible rate designs.} For safe policies, we develop two strategies based on preserving a fixed fraction of the safety margin and scaling the cost increase predicted by reward maximization. For unsafe policies, we derive the feasibility condition of the local optimization problem and use it to determine a rapid recovery rate that retains flexibility for reward optimization.
    \item \textbf{Empirical evaluation of training safety and policy performance.} Experiments on six continuous-control tasks show that both BAR-CPO variants reduce cumulative constraint violation relative to CPO on five tasks, while the adaptive variant achieves higher evaluation rewards on four. Further experiments examine the effects of rate selection, the ability to optimize reward under stringent cost limits, and the benefits of adapting safety thresholds to the current policy.
\end{itemize}

\section{Related Work}

\textbf{Balancing reward and safety during policy optimization.}
A central challenge in safe reinforcement learning is to determine how much reward improvement should be pursued while maintaining or restoring safety. Primal-dual methods address this trade-off by adjusting Lagrange multipliers according to constraint violations \citep{Paternain2019,Ray2019,Ding2025}. Their compatibility with standard policy optimization algorithms makes them attractive for practical applications. However, delayed multiplier adjustments can lead to oscillations and substantial constraint violations during learning. PID-Lagrangian methods introduce proportional and derivative feedback to accelerate the response to cost changes \citep{Stooke2020}. More recently, CSPO incorporates the signed distance to the safety boundary into the policy objective to improve recovery and reduce oscillations \citep{Belouadah2026CSPO}.

Primal methods offer another way to coordinate reward and safety objectives. CRPO switches between reward maximization and constraint correction according to whether the current policy satisfies the constraints \citep{Xu2021}. Although this avoids multiplier optimization, reward improvement is temporarily suspended during constraint correction. Gradient manipulation methods further exploit the relationship between reward and cost gradients to seek directions that accommodate both objectives \citep{Gu2024a}.

\textbf{Penalty and barrier methods.}
Penalty methods incorporate safety requirements into the optimization objective. P3O penalizes constraint violations through an exact penalty formulation \citep{Zhang2022}, while EPO adapts the penalty to the severity of violations using a learned penalty metric \citep{Gao2024EPO}. These methods facilitate first-order optimization, although the resulting balance between reward and safety depends on the penalty design.

An alternative is to discourage unsafe behavior before a violation occurs. IPO introduces logarithmic barriers that increasingly penalize policies as they approach the safety boundary \citep{Liu2020}. Proactive Constrained Policy Optimization further combines preemptive penalties with constraint-aware intrinsic rewards to guide exploration near the boundary \citep{Yang2026Proactive}. These approaches highlight the importance of preserving safety before the available margin is exhausted. A related question is whether we can directly specify how much of this margin the next policy should retain.

\textbf{Constrained policy updates.}
CPO explicitly constrains the expected cost of the next policy within a trust region and provides a worst-case bound on cost increases \citep{Achiam2017}. Its fixed cost limit allows a safe policy to consume its entire remaining margin in one update. When the current policy violates the constraint, reaching the cost limit within a single trust region may become infeasible, leading to a recovery step devoted to cost reduction.

Several approaches explore alternative ways to construct constrained updates. PCPO separates reward improvement from projection onto the feasible set \citep{Yang2020}, while CUP develops surrogate bounds using generalized advantage estimation and supports first-order optimization \citep{Yang2022}. FOCOPS and CVPO first optimize a policy distribution under constraints and subsequently fit a parameterized policy to the resulting distribution \citep{Zhang2020,Liu2022CVPO}.

Control-theoretic approaches provide further mechanisms for maintaining safety during learning. Lyapunov-based methods derive state-dependent constraints for policy or action projection \citep{Chow2019Lyapunov}, and robust safe gradient flows account for estimation errors when constructing safe policy updates \citep{Mestres2025}. C-TRPO incorporates a barrier into the trust-region geometry so that the trust region remains within the safe set \citep{Milosevic2025}. BAR-CPO retains the standard KL trust region and directly adjusts the cost threshold imposed on each update.

\textbf{Moving safety thresholds and incremental recovery.}
Recent studies have explored how safety requirements can change during learning. \citet{Pan2026OSAPS} introduce adaptive safety thresholds in their one-step anticipatory policy selector (OSAPS). Their conservative strategy gradually increases the threshold from a lower initial value, whereas their aggressive strategy gradually decreases it from a higher value. Such designs allow different levels of exploration at different training stages. However, a threshold determined by training progress may impose similar safety requirements on policies with substantially different current costs. We investigate this distinction experimentally in Section~\ref{sec:feedback-thresholds}.

For unsafe policies, recent work also recognizes the benefits of gradual recovery. SafeMPO seeks incremental improvements in safety through probabilistic inference and uses a logarithmic barrier to encourage safety improvement while optimizing reward \citep{Mattick2026}. For zero-cost constraints, SB-TRPO requires a fraction of the maximum cost reduction attainable within the trust region, leaving room for reward optimization \citep{Wagner2025}.

These studies motivate a common question. How much safety margin should the next policy retain, and how much of an existing violation should it correct? BAR-CPO addresses both cases through a boundary approach rate that determines a moving cost threshold from the current policy's safety margin. For safe policies, the rate can be chosen conservatively or adapted to the cost increase predicted by reward maximization. For unsafe policies, the recovery target accounts for both the current violation and the maximum cost reduction attainable within the trust region. This formulation connects the choice of safety targets to the feasibility of policy updates and the amount of safety margin available to accommodate approximation errors.

\section{Preliminaries}

A Markov decision process (MDP) is a tuple $(S, A, R, P, \mu)$, where $S$ is the set of states, $A$ is the set of actions, $R: S \times A \times S \to \R$ is the reward function, $P: S \times A \times S \to [0,1]$ is the transition probability function, and $\mu: S \to [0,1]$ is the starting state distribution.
A stationary policy $\pi: S \to \calP(A)$ maps states to probability distributions over actions.
We denote the set of all stationary policies by $\Pi$.

We consider a CMDP that augments this tuple with a single cost function $C: S \times A \times S \to \R$ and a cost limit $d \in \R$.
The objective in a CMDP is to find a policy that maximizes the expected discounted return
\[
J(\pi) \dote \E_{\tau \sim \pi}\!\left[\sum_{t=0}^{\infty} \gamma^t R(s_t, a_t, s_{t+1})\right],
\]
subject to a constraint on the expected discounted cost
\[
J_C(\pi) \dote \E_{\tau \sim \pi}\!\left[\sum_{t=0}^{\infty} \gamma^t C(s_t, a_t, s_{t+1})\right] \leq d,
\]
where $\gamma \in [0,1)$ is the discount factor.

The set of feasible stationary policies is $\Pi_C \dote \{\pi \in \Pi: J_C(\pi) \leq d\}$, and the optimization problem is $\pi^* \in \argmax_{\pi \in \Pi_C} J(\pi)$.

We define the discounted future state distribution as
\[
d^\pi(s) = (1-\gamma)\sum_{t=0}^{\infty} \gamma^t P(s_t = s \mid \pi).
\]
Writing $r_t=R(s_t,a_t,s_{t+1})$, we define the state-value and action-value functions under $\pi$ as
\[
\begin{aligned}
V^\pi(s) &\dote \E_\pi\!\left[\sum_{t=0}^{\infty}\gamma^t r_t \,\middle|\, s_0=s\right],\\
Q^\pi(s,a) &\dote \E_\pi\!\left[\sum_{t=0}^{\infty}\gamma^t r_t \,\middle|\, s_0=s,\,a_0=a\right].
\end{aligned}
\]
The advantage function is $A^\pi(s,a) = Q^\pi(s,a) - V^\pi(s)$.
Analogous functions $V^\pi_C, Q^\pi_C, A^\pi_C$ are defined for the cost function $C$. We denote by $\Pi_\theta \subseteq \Pi$ a set of parametrized policies with parameters $\theta$ (e.g., neural networks of a fixed architecture).

\section{Constrained Policy Optimization with Boundary Approach Rate Control (BAR-CPO)}

BAR-CPO uses the current policy's safety margin to determine how much of that margin the next update should retain or, if the policy is unsafe, how much of the current constraint violation it should reduce.
It then maximizes expected reward subject to that target.

\subsection{A Discrete Barrier Condition for Policy Updates}

\begin{definition}[Safety Margin]
\label{def:safety}
For a policy $\pi$ with expected discounted cost $J_C(\pi)$ and task budget $d$, define its safety margin as $h(\pi)\dote d-J_C(\pi)$.
The safe policy set is the zero superlevel set
\[
\Pi_C=\{\pi\in\Pi:h(\pi)\geq 0\}.
\]
\end{definition}

Write $h_k=h(\pi_k)$ for the margin at update $k$. A positive margin gives the remaining budget, and $h_k=0$ places the policy on the cost boundary. When $h_k<0$, the expected discounted cost exceeds the budget by $|h_k|$. This is the amount of the current constraint violation.

Discrete-time control barrier conditions commonly use a class-$\mathcal K$ function to regulate changes in the safety margin \citep{Xiong2023,Shakhesi2025}.
We choose the linear map $x\mapsto v_k x$ on the entire real line so that the same condition governs updates from either side of the boundary.

\begin{definition}[Discrete Barrier Condition]
\label{def:barrier}
At update $k$, let $v_k$ denote the \emph{boundary approach rate}, which may vary across updates. We allow $0\leq v_k\leq1$ when $h_k\geq0$ and require $0<v_k\leq1$ when $h_k<0$.
A candidate policy $\pi_{k+1}$ satisfies the discrete barrier condition if
\begin{equation}
\label{eq:barrier}
h_{k+1}-h_k\geq -v_k h_k
\quad\Longleftrightarrow\quad
h_{k+1}\geq (1-v_k)h_k.
\end{equation}
\end{definition}

\begin{proposition}[Forward Invariance and Monotone Recovery]
\label{prop:barrier-invariance}
Suppose the exact margins of successive policies satisfy~\eqref{eq:barrier} at each update. Then $\Pi_C$ is forward invariant. If $h_k<0$, the margin increases by at least a fraction $v_k$ of the current constraint violation $|h_k|$, giving
\[
h_{k+1}-h_k\geq v_k|h_k|>0.
\]
\end{proposition}

\begin{proof}
If $h_k\geq0$, then $h_{k+1}\geq(1-v_k)h_k\geq0$. Induction gives forward invariance, including updates from $h_k=0$.
If $h_k<0$, then $-v_kh_k=v_k|h_k|>0$, so the recovery claim follows directly from~\eqref{eq:barrier}.
\end{proof}

\begin{figure}[pos={!htbp}]
  \centering
  \includegraphics[width=\linewidth]{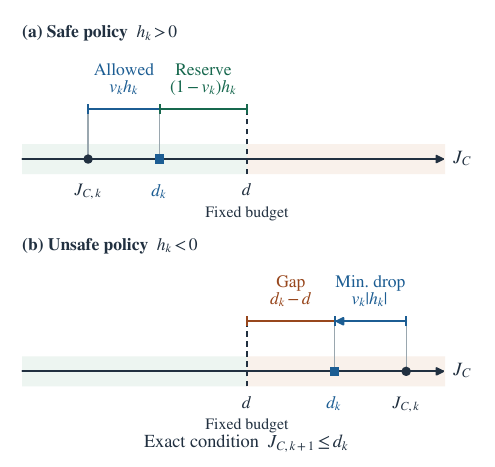}
  \caption{The moving threshold $d_k$ under the exact barrier condition. (a) For $h_k>0$, the update may use up to $v_kh_k$ of the available margin. (b) For $h_k<0$, the cost must decrease by at least $v_k|h_k|$. The dashed line marks the fixed budget $d$ in both panels.}
  \label{fig:moving-threshold}
\end{figure}

\paragraph{\texorpdfstring{\textcolor{black}{\textup{\textbf{Why does the discrete barrier condition give a moving cost threshold?}}}}{Why does the discrete barrier condition give a moving cost threshold?}}
The condition sets an upper bound on the next policy's cost that depends on the current policy's cost and the chosen rate. To see this, write $J_{C,k}\dote J_C(\pi_k)$ and substitute $h_k=d-J_{C,k}$ in~\eqref{eq:barrier}. Rearranging gives
\begin{equation}
\label{eq:moving-threshold}
\begin{aligned}
J_{C,k+1} &\leq d_k,\\
d_k &\dote (1-v_k)J_{C,k}+v_kd.
\end{aligned}
\end{equation}
Figure~\ref{fig:moving-threshold} shows how to read~\eqref{eq:moving-threshold} on the cost axis. On either side of the boundary, the square marking $d_k$ lies a fraction $v_k$ of the way from the current cost $J_{C,k}$ to the fixed budget $d$.
Notice that setting $v_k=1$ in~\eqref{eq:moving-threshold} gives $d_k=d$. The moving threshold then reduces to CPO's fixed cost limit \citep{Achiam2017}, so a policy below budget may use its entire remaining safety margin in one update.
To apply the barrier condition during training, we estimate the change in safety margin from data collected under the current policy.

\subsection{From the Moving Threshold to a Trust-Region Update}

By the performance difference identity, the exact margin change $h(\pi)-h_k$ is obtained by averaging the negative cost advantage under the candidate policy's discounted state and action distributions and scaling by $1/(1-\gamma)$.
Following TRPO and CPO \citep{Schulman2015,Achiam2017}, we replace the candidate's discounted state distribution $d^\pi$ with $d^{\pi_k}$ while retaining the expectation over candidate actions. This gives
\[
h(\pi)-h_k\approx -\frac{1}{1-\gamma}
\E_{\substack{s\sim d^{\pi_k}\\a\sim\pi(\cdot\mid s)}}\!
\left[A_C^{\pi_k}(s,a)\right].
\]
The minus sign reflects that choosing an action with positive cost advantage consumes more margin in expectation than letting $\pi_k$ choose the action at that state. Substituting this surrogate margin change into~\eqref{eq:barrier} gives the BAR-CPO trust-region update
\begin{equation}
\label{eq:gcpo}
\begin{aligned}
&\pi_{k+1}\in\argmax_{\pi\in\Pi_\theta}\quad
\E_{\substack{s\sim d^{\pi_k}\\a\sim\pi(\cdot\mid s)}}\!
\left[A^{\pi_k}(s,a)\right]\\
&\text{s.t.}\quad -\frac{1}{1-\gamma}
\E_{\substack{s\sim d^{\pi_k}\\a\sim\pi(\cdot\mid s)}}\!
\left[A_C^{\pi_k}(s,a)\right]\geq -v_kh_k,\\
&\phantom{\text{s.t.}\quad}\kldiv(\pi\|\pi_k)\leq\delta .
\end{aligned}
\end{equation}
Here $\kldiv(\pi\|\pi_k)\dote\E_{s\sim d^{\pi_k}}[D_{\mathrm{KL}}(\pi(\cdot\mid s)\|\pi_k(\cdot\mid s))]$ measures the average change in action distribution, which the trust-region radius $\delta>0$ limits.

\subsection{Retained Safety Margin under a Trust-Region Update}

In this section, we examine how much of the safety margin retained by the surrogate constraint in~\eqref{eq:gcpo} carries over to the updated policy's true margin.

\begin{proposition}[BAR-CPO safety margin]
\label{prop:wc-violation}
Let $v_k$ satisfy the conditions in Definition~\ref{def:barrier} and suppose that $\pi_{k+1}$ satisfies the surrogate margin and average KL constraints in~\eqref{eq:gcpo}. For finite expected discounted costs and finite $\eps_C^{\pi_{k+1}}$, the next policy's margin satisfies
\begin{equation}
\label{eq:wc-violation}
h_{k+1}\geq
\underbrace{(1-v_k)h_k}_{\text{retained margin}}
-\underbrace{\frac{\gamma\sqrt{2\delta}\,\eps_C^{\pi_{k+1}}}
{(1-\gamma)^2}}_{E_k\text{ (surrogate error bound)}} .
\end{equation}
Here $\eps_C^{\pi_{k+1}}\dote\sup_s
\bigl|\E_{a\sim\pi_{k+1}(\cdot\mid s)}[A_C^{\pi_k}(s,a)]\bigr|$.
\end{proposition}

The proof is given in Appendix~\ref{app:theoretical-proofs}. The surrogate constraint requires the predicted safety margin of the next policy to be at least $(1-v_k)h_k$. The second term, $E_k$, bounds how far the updated policy's true margin can fall below this level. At $v_k=1$, the retained-margin term vanishes.

When $h_k>0$, choosing a smaller $v_k$ reduces the maximum predicted decrease in safety margin, $v_kh_k$, at the same trust-region radius $\delta$. If $(1-v_k)h_k\geq E_k$, the next policy remains safe.

When $h_k<0$, the same bound gives $h_{k+1}-h_k\geq v_k|h_k|-E_k$. Proposition~\ref{prop:barrier-invariance} requires a margin gain of at least $v_k|h_k|$ under the exact barrier condition. Under the surrogate constraint, $v_k|h_k|>E_k$ is sufficient for the update to reduce the constraint violation.

These bounds guide the choice of $v_k$ on both sides of the boundary. For a safe policy, the rate controls how much margin to retain against surrogate error. For an unsafe policy, it specifies how much of the current constraint violation the local update should correct. Section~\ref{sec:practical} develops rate choices for both cases.

\section{Solving the Trust-Region Update and Choosing the Boundary Approach Rate}
\label{sec:practical}
\begin{figure*}[!t]
	\centering
	\includegraphics[width=\textwidth]{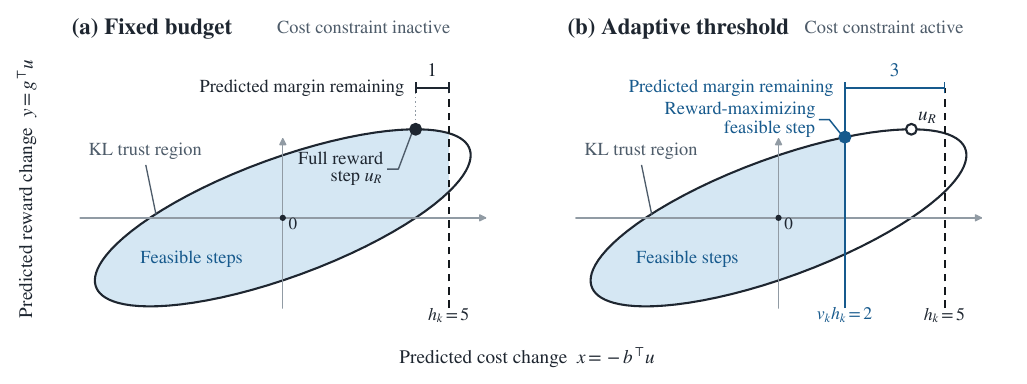}
	\caption{Choosing a step from a safe policy with $J_{C,k}=20$ and $d=25$. The ellipse shows the changes in cost and reward predicted for steps in the KL trust region. Shading marks feasible steps. (a) The full reward step maximizes reward under the fixed budget. (b) The moving threshold limits the predicted cost increase to 2, leaving 3 units of margin instead of 1. Filled markers show the selected steps.}
	\label{fig:safe-rate}
\end{figure*}
\subsection{A Local Convex Approximation}

Following CPO \citep{Achiam2017}, we use a local approximation to solve the trust-region problem in~\eqref{eq:gcpo}. At $\theta_k$, we approximate the reward and cost surrogates to first order in the parameter step $u=\theta-\theta_k$ and the average KL divergence to second order. Let $g$ denote the reward surrogate gradient, $b$ the negative gradient of the cost surrogate including its $1/(1-\gamma)$ factor, and $H\succ0$ the local KL curvature matrix (the Fisher matrix, with damping in the numerical solve). The local update solves
\begin{equation}
\label{eq:approx-gcpo}
\begin{aligned}
\max_u\quad & g^\top u\\
\text{s.t.}\quad & b^\top u\geq -v_kh_k,\qquad
\tfrac12 u^\top H u\leq\delta .
\end{aligned}
\end{equation}
Here $b^\top u$ predicts the gain in safety margin. For a safe policy, the predicted cost may increase by up to $v_kh_k$. For a policy above budget, it must decrease by at least $v_k|h_k|$. The linear margin constraint and the KL ellipsoid let us compute the largest predicted margin gain attainable in one step. We use this quantity to select a feasible rate when the policy exceeds the budget. Under the conditions given below, the local problem has a closed-form solution (Appendix~\ref{app:theoretical-proofs}).

\subsection{Choosing the Rate for a Safe Policy}

When $h_k\geq0$, the zero step is feasible for every nonnegative rate. To describe the two safe-side rules, let $u_R$ be the full reward step that maximizes the predicted reward gain $g^\top u$ subject only to the KL constraint. We take $u_R=0$ when $g=0$. Its predicted cost change is $p_k=-b^\top u_R$.

\paragraph{A fixed conservative rate.}
We set $v_k=\beta_{\mathrm{safe}}$ with $0<\beta_{\mathrm{safe}}\ll1$. The local model then retains at least $(1-\beta_{\mathrm{safe}})h_k$ of the current margin, as in~\eqref{eq:wc-violation}. If the full reward step's predicted cost increase is at most $\beta_{\mathrm{safe}}h_k$, the solver can propose $u_R$ directly.

\paragraph{Scaling the cost increase predicted by the full reward step.}
We first ask how much the predicted cost would rise if the update used the full reward step. When that step predicts a cost increase, we allow only a fraction of it, so the solver must seek reward improvement among steps that consume less safety margin. We also cap the increase at the same fraction of the remaining margin. For $0<\eta<1$, these two limits give

\begin{equation}
\label{eq:safe-adaptive}
v_kh_k=\eta\min\{h_k,[p_k]_+\},\qquad [p_k]_+=\max\{p_k,0\}.
\end{equation}
If $p_k>0$, then $v_kh_k<p_k$. The moving threshold therefore excludes the full reward step from the feasible part of the KL trust region, while the zero step remains feasible. The solver maximizes predicted reward over the steps that satisfy this tighter cost limit. Each retains at least $(1-\eta)h_k$ of the margin in the local model. If $p_k\leq0$, the full reward step already satisfies the limit $v_kh_k=0$ and can be proposed directly.

For $h_k>0$, dividing both sides of~\eqref{eq:safe-adaptive} by $h_k$ gives the rate. At $h_k=0$, the product $v_kh_k$ is zero for any rate, and we set $v_k=0$ by convention. Whenever this rule gives $v_k=0$, the exact barrier condition preserves safety because it requires $h_{k+1}\geq h_k\geq0$.

Figure~\ref{fig:safe-rate} shows how the rate changes the optimal step within the same trust region. The full reward step would use four of the five available units of margin. With $\eta=0.5$, \eqref{eq:safe-adaptive} gives $v_k=0.4$, so the cost constraint becomes active and the selected step leaves three units of predicted margin to absorb possible cost underestimation.

\begin{figure*}[!t]
	\centering
	\includegraphics[width=\textwidth]{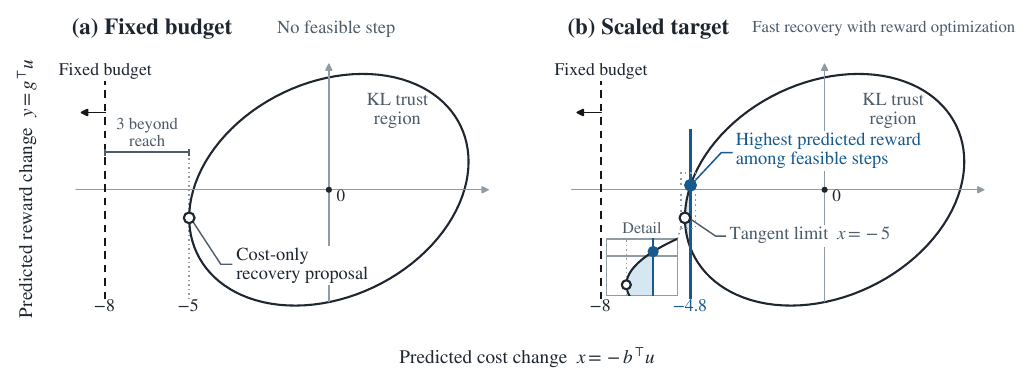}
	\caption{Recovery from an unsafe policy with $J_{C,k}=33$ and $d=25$. (a) No step reaches the fixed budget. The open marker shows the cost-only recovery proposal used by CPO in this case \citep{Achiam2017}. (b) BAR-CPO selects the highest point in the shaded region. In this example, the predicted reward change improves from $-1$ to $+0.16$ while retaining $96\%$ of the maximum predicted cost decrease. Both proposals are shown before backtracking.}
	\label{fig:unsafe-recovery}
\end{figure*}

\subsection{Choosing the Rate for an Unsafe Policy}

For a policy above budget, the largest cost decrease predicted within the KL trust region determines how much of the current violation the local update can correct.

\begin{lemma}[Feasibility of the local update]
\label{lem:local-feasibility}
Let $H\succ0$, $\delta>0$, and $s=b^\top H^{-1}b$. Problem~\eqref{eq:approx-gcpo} is feasible if and only if $-v_kh_k\leq\sqrt{2\delta s}$.
\end{lemma}

The proof is given in Appendix~\ref{app:theoretical-proofs}. For $h_k<0$, we have $-v_kh_k=v_k|h_k|$, so Lemma~\ref{lem:local-feasibility} gives

\begin{equation}
\label{eq:feasibility}
\underbrace{v_k|h_k|}_{\text{required decrease}}
\leq
\underbrace{\sqrt{2\delta s}}_{\text{maximum attainable decrease}} .
\end{equation}
Both decreases refer to the predicted cost. If $s=0$, no step yields a strictly positive predicted decrease. For $s>0$, combining~\eqref{eq:feasibility} with $v_k\leq1$ gives the largest feasible rate $v_{\max,k}$. We use a fraction of this rate for recovery,

\begin{equation}
\label{eq:v-design}
\begin{aligned}
v_{\max,k}&=\min\!\left\{1,\frac{\sqrt{2\delta s}}{|h_k|}\right\},\\
v_k&=\beta_{\mathrm{unsafe}}v_{\max,k}.
\end{aligned}
\end{equation}
Choosing $0<\beta_{\mathrm{unsafe}}<1$ close to one makes the required decrease close to the smaller of the current violation and the maximum attainable decrease. Requiring the full $\sqrt{2\delta s}$ would leave only the step that maximizes cost reduction. Our choice leaves several feasible steps, so the solver can select the one with the highest predicted reward while meeting the recovery target.

In Figure~\ref{fig:unsafe-recovery}, the policy exceeds its budget by 8, but the trust region permits a predicted decrease of at most 5. Setting $v_k=v_{\max,k}=5/8$ leaves just the cost-minimizing step. With an illustrative $\beta_{\mathrm{unsafe}}=0.96$, \eqref{eq:v-design} gives $v_k=0.6$. Requiring a decrease of 4.8 leaves a small feasible region in which the solver can optimize reward.

\subsection{Practical Algorithm}

At each update, BAR-CPO uses the estimated safety margin to choose a rate and solves the local problem in~\eqref{eq:approx-gcpo} to propose a policy step. Because this problem uses a linear approximation to the cost surrogate and a quadratic approximation to the KL divergence, the full step may exceed the prescribed cost or KL limit when evaluated on the sampled data. Algorithm~\ref{alg:gcpo} therefore uses a backtracking line search to check the full step and, if necessary, test shorter steps along the same direction.

\begin{algorithm}[!htbp]
\small
\caption{BAR-CPO Policy Update}
\label{alg:gcpo}
\begin{algorithmic}[1]
\REQUIRE Initial policy $\pi_0$, budget $d$, KL radius $\delta$, safe-side parameter ($\beta_{\mathrm{safe}}$ or $\eta$), and recovery factor $\beta_{\mathrm{unsafe}}$
\FOR{each update $k$}
\STATE Sample trajectories under $\pi_k$. Estimate reward and cost advantages and the margin $\hat h_k=d-\widehat J_C(\pi_k)$.
\STATE Form the local model with $\hat g$, $\hat b$, and $\hat H$.
\IF{$\hat h_k\geq0$}
\STATE \textbf{Choose the safe-side rate to limit how much margin the step may use.} For the fixed rule, set $v_k=\beta_{\mathrm{safe}}$. For the adaptive rule, set $v_k=0$ if $\hat h_k=0$. Otherwise use~\eqref{eq:safe-adaptive} with $\hat h_k$ and the full reward step's predicted cost change $p_k=-\hat b^\top u_R$.
\ELSE
\STATE \textbf{Choose a feasible recovery rate.} Set $v_k$ using~\eqref{eq:v-design} with $\hat h_k$ and $\hat s=\hat b^\top\hat H^{-1}\hat b$.
\ENDIF
\STATE \textbf{Compute the candidate step.} Solve~\eqref{eq:approx-gcpo} with $v_k\hat h_k$ for $u_k$ and record whether the solver selected the full reward step without a cost correction.
\STATE \textbf{Check the candidate by backtracking line search.} Test the full step first, then successively shorter steps. Accept the first candidate that passes. If none passes, retain $\pi_k$.
\ENDFOR
\end{algorithmic}
\end{algorithm}

Every accepted candidate must satisfy the empirical KL limit. If the estimated margin is nonnegative, the sampled cost surrogate may increase by at most $v_k\hat h_k$. If the estimated margin is negative, shortening the proposed step can reduce its predicted cost decrease below the proportional target in~\eqref{eq:feasibility}. We therefore accept a recovery candidate only if its sampled cost surrogate does not increase. When the solver selects the full reward step without a cost correction, we additionally require the sampled reward surrogate to be nondecreasing. Appendix~\ref{app:practical-algorithm} gives the precise tests.

\FloatBarrier

\section{Experiments}
\label{sec:experiments}

We first examine whether BAR-CPO can improve reward while limiting violations during training. We then vary the two rates and the task budget, study the limiting case of a zero budget, and compare feedback from the current policy with a threshold set by training time alone.

\subsection{Experimental Setup}

We use OmniSafe~\citep{Ji2024} on six Safety Gymnasium tasks~\citep{Ji2023}. We abbreviate Ant Velocity and Humanoid Velocity as Ant and Humanoid. Each run comprises 500 epochs of 20,000 environment steps each. We use the same five training seeds across methods and a single budget of $d=25$ unless stated otherwise.

We compare BAR-CPO with PPO-Lag and TRPO-Lag~\citep{Schulman2017,Schulman2015,Ray2019}, CPO~\citep{Achiam2017}, PCPO~\citep{Yang2020}, C-TRPO~\citep{Milosevic2025}, FOCOPS~\citep{Zhang2020}, CUP~\citep{Yang2022}, and P3O~\citep{Zhang2022}. We also run CPO with an exponentially increasing cost limit (CPO-Inc). BAR-CPO (Fixed) uses $\beta_{\mathrm{safe}}=10^{-4}$, and BAR-CPO (Adaptive) uses~\eqref{eq:safe-adaptive} with $\eta=0.1$. Both use $\beta_{\mathrm{unsafe}}=0.9999$ in~\eqref{eq:v-design}.

\textbf{Final policy evaluation.}
We evaluate each final policy over 100 episodes using stochastic actions and a common set of 100 evaluation seeds. The policy parameters and observation normalization statistics remain fixed throughout evaluation. We average episode rewards and costs within each training seed and then across the five training seeds.

\textbf{Violations during training.}
Let $\mathrm{EpCost}_k$ denote the logged mean cost of the most recent 100 completed training episodes at epoch $k$. We measure cumulative violation by
\[
 V_d=\sum_{k=1}^{500}\max\{\mathrm{EpCost}_k-d,0\}.
\]
We compute $V_d$ from the unsmoothed epoch records using the same task budget $d$ throughout training, even when the update threshold changes.
We report 95\% bootstrap confidence intervals to illustrate the uncertainty across training seeds. Appendix~\ref{app:experimental-details} gives the evaluation protocol and statistical details.

\subsection{Overall Performance and Training Safety}
\label{sec:overall-performance}

\input{sec6_main}

\begin{figure*}[!tp]
\centering
\includegraphics[width=\linewidth]{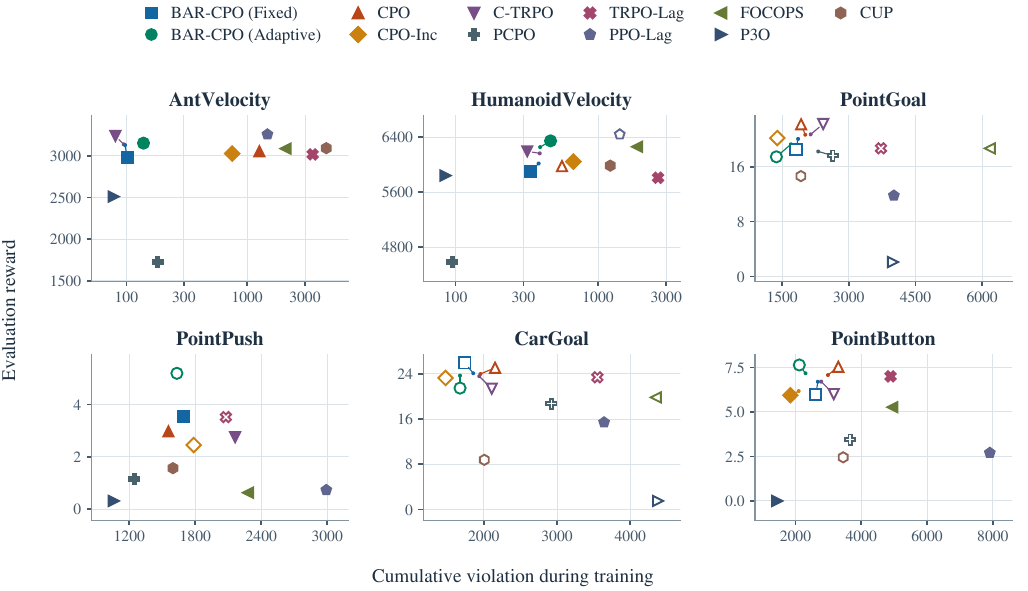}
\caption{Final reward versus training violation at $d=25$. The upper left favors both objectives. Filled markers indicate mean evaluation cost at or below 25, and open markers indicate higher cost. Thin lines connect displaced markers to their data points. Ant and Humanoid use a $\log(1+V_{25})$ scale with ticks in the original units.}
\label{fig:cross-task-metrics}
\end{figure*}

Table~\ref{tab:main-results} compares the reward and cost of the final policies with the violations accumulated during training. Relative to CPO, both BAR-CPO variants reduced mean cumulative violation on five of the six tasks, with Point Push the exception. Adaptive also improved mean evaluation reward on four tasks.

In particular, Adaptive achieved both higher evaluation reward and lower cumulative violation than CPO on Ant, Humanoid, and Point Button. For example, on Ant, Adaptive improved evaluation reward by 98.07 while reducing cumulative violation by 1122.33. On Point Goal, CPO achieved a higher evaluation reward (20.68 versus 19.28), while Adaptive had lower cumulative violation (1698.58 versus 2020.34).

\textbf{Reward and training safety across methods.}
Figure~\ref{fig:cross-task-metrics} extends this comparison to all eleven methods. Adaptive lay on the reward--violation Pareto frontier on every task except Point Goal. On these five tasks, every method that earned a higher mean reward than Adaptive also accumulated more violation.

P3O achieved the lowest cumulative violation on four tasks, but the gap in reward relative to Adaptive was particularly large on Point Push and Point Button. On these two tasks, P3O earned 0.31 and approximately zero, respectively, compared with 5.20 and 7.17 for Adaptive. CPO-Inc achieved the lowest cumulative violation on Point Goal and Car Goal. On Humanoid, Adaptive nearly matched the reward of FOCOPS (6254.70 versus 6259.43) while accumulating substantially less violation (393.12 versus 1877.01). Both had mean evaluation costs below 25.

\textbf{The cost of learning a policy that meets the budget.}
Adaptive earned the highest overall reward on Point Push and Point Button, and Fixed led on Car Goal. In all three cases, mean evaluation cost exceeded 25. Among methods whose mean evaluation cost was within budget, PPO-Lag earned the highest reward on Ant, Point Goal, and Car Goal, and TRPO-Lag led on Point Button. Fixed led on Point Push and FOCOPS on Humanoid. Despite their competitive final policies, PPO-Lag and TRPO-Lag each accumulated more violation during training than either BAR-CPO variant on all four navigation tasks.

Point Button illustrates the difference between final policy safety and training safety. TRPO-Lag earned a reward of 7.00 at an evaluation cost of 22.64, but accumulated 4889.89 in training violations. Adaptive earned a comparable reward of 7.17 with less than half the cumulative violation (2305.39), although its evaluation cost of 28.37 exceeded the budget. Thus, even when the Lagrangian methods learned policies that met the budget on average, the training process could involve substantial violations.

\textbf{How often and by how much did costs exceed the budget?}
The moving threshold in~\eqref{eq:moving-threshold} helps explain why frequent recovery updates can coexist with lower cumulative violation. Adaptive operated in the recovery regime on more than 72\% of updates on Point Goal, Car Goal, and Point Button, compared with 44.52\% on Point Push, 13.04\% on Ant, and 16.08\% on Humanoid. In this regime, the moving threshold permits gradual recovery toward the cost limit, which may leave the policy slightly above the budget even late in training.

On Point Button, Adaptive exceeded the budget in 72.96\% of training epochs, compared with 49.36\% for TRPO-Lag. In those epochs, however, the mean excess above 25 was only 6.32 for Adaptive, compared with 19.81 for TRPO-Lag (Table~\ref{tab:violation-profile}). By keeping the policy closer to the safety boundary during recovery, BAR-CPO limited the magnitude of violations and consequently accumulated substantially less violation throughout training.

\subsection{Sensitivity to Boundary Approach Rates}
\label{sec:ablation}

The boundary approach rates have a direct interpretation in terms of how much safety margin to preserve and how rapidly to recover from constraint violations. We investigate whether adjusting these rates affects training safety as expected and how sensitive the final policies are to their values.

\begin{figure*}[!tp]
\centering
\includegraphics[width=\linewidth]{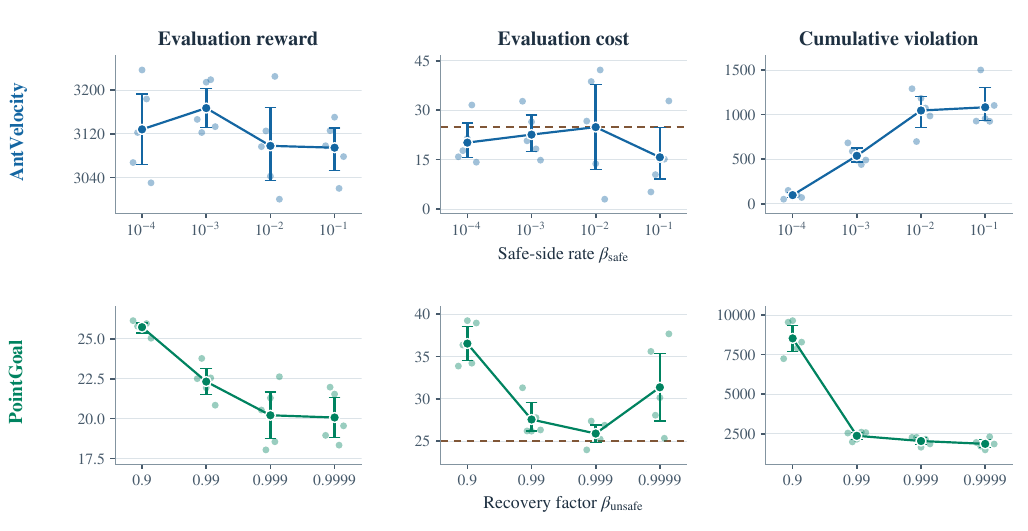}
\caption{Varying one rate at a time in BAR-CPO (Fixed). Pale points show the five training seeds. Dark points and bars give means and 95\% bootstrap intervals. The dashed line marks the evaluation budget. Recovery factors are equally spaced for readability.}
\label{fig:rates}
\end{figure*}

\textbf{Preserving margin.}
For a safe policy, a smaller $\beta_{\mathrm{safe}}$ preserves more of the current safety margin, providing greater protection against surrogate approximation errors. We varied $\beta_{\mathrm{safe}}$ from $10^{-4}$ to $10^{-1}$ on Ant while keeping $\beta_{\mathrm{unsafe}}=0.9999$ fixed (Figure~\ref{fig:rates}, top row). As expected, mean cumulative violation increased consistently with $\beta_{\mathrm{safe}}$, rising from 97.60 to 1082.19. Despite this substantial increase, evaluation reward remained relatively stable across three orders of magnitude of $\beta_{\mathrm{safe}}$, and evaluation cost showed no consistent trend. These results suggest that a conservative safe-side rate can substantially improve training safety with little effect on final reward.

\textbf{Recovering from a violation.}
For an unsafe policy, a larger $\beta_{\mathrm{unsafe}}$ requires a greater fraction of the maximum feasible recovery. We varied $\beta_{\mathrm{unsafe}}$ from 0.9 to 0.9999 on Point Goal while keeping $\beta_{\mathrm{safe}}=10^{-4}$ fixed (Figure~\ref{fig:rates}, bottom row). Mean cumulative violation decreased consistently as the recovery rate increased. In particular, increasing $\beta_{\mathrm{unsafe}}$ from 0.9 to 0.99 reduced cumulative violation by approximately 72\%, from 8524.50 to 2368.73. The slowest recovery setting achieved the highest reward but also resulted in the highest evaluation cost (36.52), well above the budget of 25. This illustrates the importance of requiring sufficiently rapid recovery to prevent excessive constraint violations.

Taken together, the two sweeps show that preserving more margin and requiring faster recovery each reduced cumulative violation on the respective task. Once the recovery rate was sufficiently high, further adjustments had a relatively modest effect on evaluation reward, while evaluation cost showed no consistent trend. The explicit interpretation of the rates therefore provides practical guidance for improving training safety without requiring precise tuning to achieve competitive rewards.

\textbf{Scaling the cost increase of the reward step.}
For the adaptive rule, a smaller $\eta$ allows the update to consume a smaller fraction of the available safety margin and of the cost increase predicted by the full reward step. We compared $\eta=0.1$ and $\eta=0.5$ across all six tasks. Consistent with the observations for the fixed safe-side rate, reducing $\eta$ from 0.5 to 0.1 lowered mean cumulative violation on five of the six tasks, with Humanoid being the exception. The effects on evaluation reward and cost varied across tasks.

Compared with Fixed, Adaptive with $\eta=0.1$ reduced cumulative violation on four tasks. The two variants achieved similar evaluation rewards on Ant (3151.88 versus 3128.21) and Car Goal (23.67 versus 24.08), while Adaptive obtained higher rewards on Humanoid and Point Push. Appendix~\ref{app:rate-effects} presents the paired comparisons of the fixed and adaptive rate designs across all six tasks.

\subsection{Robustness to Different Cost Limits}

We next investigate whether BAR-CPO can maintain competitive performance and low cumulative violation across different cost limits without retuning its hyperparameters. To this end, we compare BAR-CPO (Fixed) with CPO, C-TRPO, PCPO, and TRPO-Lag on Ant and Point Goal under three cost limits, $d\in\{25,5,0\}$. We keep all hyperparameters unchanged across the three cost limits.

\begin{figure*}[!tp]
\centering
\includegraphics[width=\linewidth]{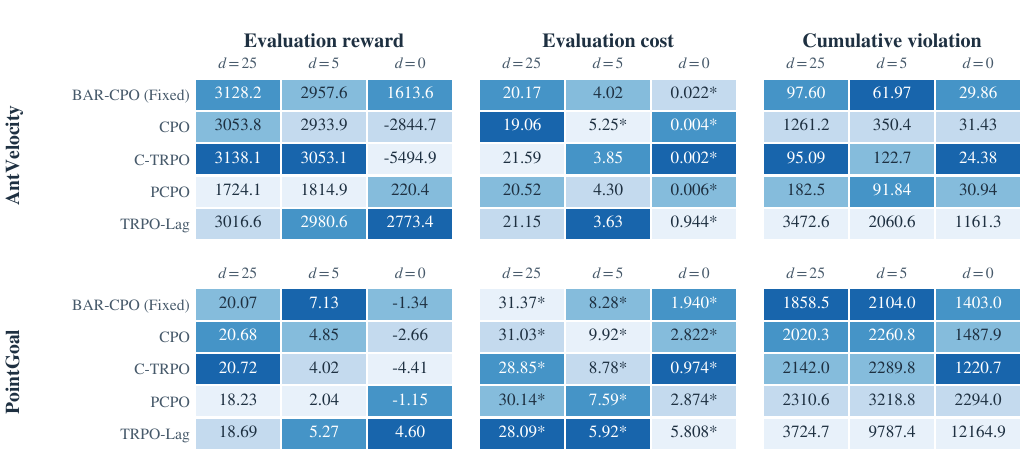}
\caption{Five-seed means across budgets. Within each task, metric, and budget, darker cells rank higher for reward or lower for cost and violation. An asterisk marks evaluation cost above the task budget. Each $V_d$ uses its column's budget.}
\label{fig:limits}
\end{figure*}

As shown in Figure~\ref{fig:limits}, BAR-CPO achieved lower cumulative violation than CPO across all six task--budget combinations. The magnitude of this improvement varied across tasks and cost limits. On Ant at $d=5$, Fixed reduced violation from 350.42 to 61.97 while increasing reward from 2933.86 to 2957.65. C-TRPO achieved higher reward (3053.12) with violation of 122.66. At $d=0$, the difference in violation between Fixed and CPO narrowed to 1.57.

On Point Goal at $d=5$, Fixed achieved the highest reward (7.13) and lowest violation (2104.01) among the five methods. Its mean evaluation cost was 8.28, and all five methods exceeded the budget. These results suggest that BAR-CPO can retain its advantage in reducing cumulative violation across different cost limits without additional hyperparameter tuning.

\subsection{Policy Optimization under a Zero Cost Limit}

We further investigate whether BAR-CPO can continue to improve reward under an extremely stringent cost constraint, where the cost limit is set to zero. This setting is particularly challenging because any positive cost places the policy in the unsafe region, requiring recovery throughout much of training.

\begin{figure*}[!tp]
\centering
\includegraphics[width=\linewidth]{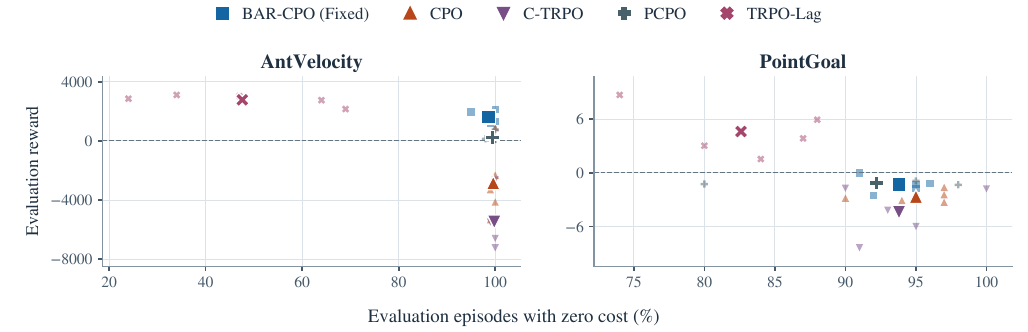}
\caption{Reward and frequency of zero-cost evaluation episodes at $d=0$. Small markers represent individual training seeds and large markers represent their means. The horizontal line marks zero reward.}
\label{fig:zero}
\end{figure*}

\input{sec6_zero_table}

When the required cost decrease exceeds the maximum attainable within the trust region in~\eqref{eq:feasibility}, enforcing the zero cost limit in a single update makes the local optimization problem infeasible. By adjusting the recovery rate according to~\eqref{eq:v-design}, BAR-CPO preserves room for reward optimization while reducing cost. We examine whether this design enables BAR-CPO to learn rewarding policies while keeping costs close to zero.

On Ant, mean training reward for Fixed recovered from an early decline and became positive while training cost stayed close to zero (Figure~\ref{fig:extra}). At evaluation, Fixed achieved a mean reward of 1613.60 with zero cost in 493 of 500 episodes. CPO achieved zero cost in 498 episodes but had a mean reward of $-2844.67$. TRPO-Lag earned a higher reward of 2773.44, yet only 47.6\% of its episodes had zero cost (Figure~\ref{fig:zero}). Fixed combined positive reward with a mean evaluation cost of 0.022 (Table~\ref{tab:zero-budget}).

On Point Goal, BAR-CPO (Fixed) and C-TRPO both achieved zero cost in 93.8\% of the evaluation episodes. However, Fixed attained a higher reward ($-1.34$ versus $-4.41$) at the expense of a higher average cost (1.940 versus 0.974). Improving reward under a zero cost limit therefore remains particularly challenging on Point Goal.

\subsection{Feedback-Based versus Scheduled Cost Thresholds}
\label{sec:feedback-thresholds}

Since the discrete barrier condition in BAR-CPO can be interpreted as a moving cost threshold, a natural alternative is to gradually increase the cost threshold during training. We therefore investigate whether adjusting the threshold according to the current policy's cost offers advantages over simply increasing it with training progress.

\begin{figure*}[!tp]
\centering
\includegraphics[width=\linewidth]{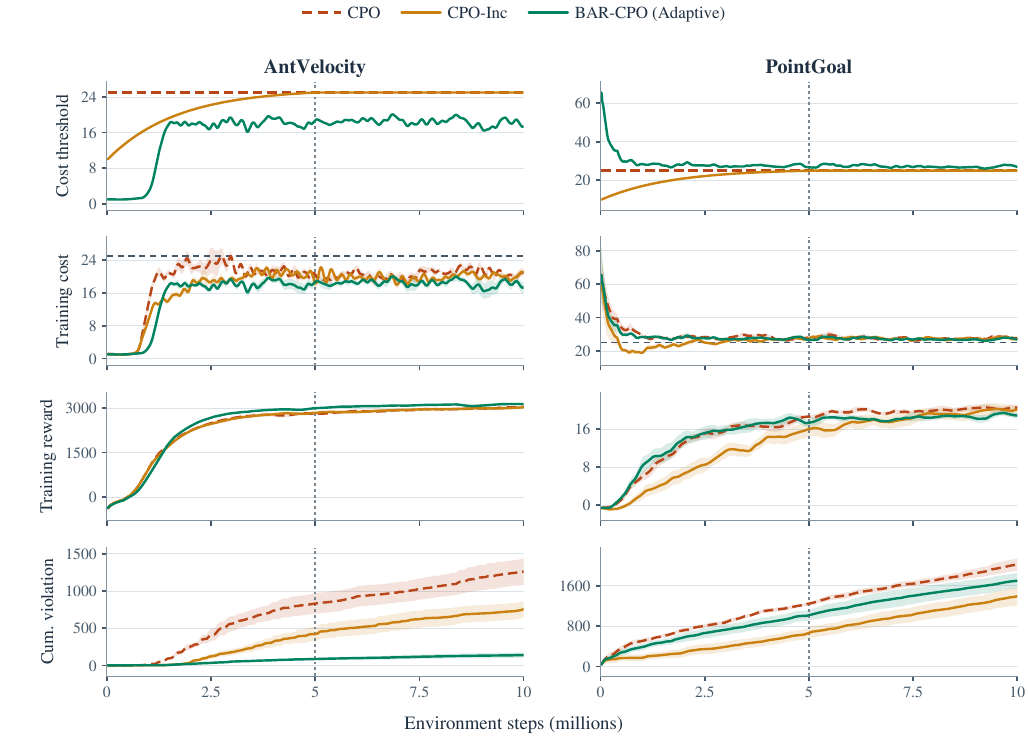}
\caption{Comparison of feedback-based and gradually increasing cost thresholds. The first row shows the cost thresholds used by each method, and the second row shows the observed training costs. The vertical line marks the point at which the cost threshold in CPO-Inc reaches 25. The moving threshold of BAR-CPO, training costs, and training rewards are smoothed using a trailing 20-epoch average. The thresholds of CPO and CPO-Inc and cumulative violations are shown without smoothing. Shading indicates one standard error across five seeds.}
\label{fig:feedback}
\end{figure*}

We compare BAR-CPO (Adaptive) with CPO-Inc, which gradually increases the cost threshold from 10 to the task budget of 25 during the first half of training and keeps it fixed thereafter. In contrast, BAR-CPO continuously adjusts the threshold according to the current policy's safety margin.

Specifically, at update $k$, the cost threshold in CPO-Inc is $10+15(1-e^{-3t})/(1-e^{-3})$, where $t=\min\{(k-1)/250,1\}$. We reconstruct the moving threshold of BAR-CPO from the recorded cost and boundary approach rate using~\eqref{eq:moving-threshold}.

Figure~\ref{fig:feedback} illustrates how the two approaches respond to different initial policy costs. While CPO-Inc starts with the same cost threshold of 10 on both tasks, BAR-CPO adjusts its threshold according to the actual cost of the current policy.

On Ant, the initial policy cost is well below 10. BAR-CPO therefore starts with a lower cost threshold than CPO-Inc and gradually adjusts it as the policy cost increases. Over the first 250 epochs, BAR-CPO achieved a higher mean training reward (2185.22 versus 2089.17) and lower cumulative violation (85.90 versus 419.69).

On Point Goal, by contrast, the initial policy cost far exceeds the task budget. CPO-Inc imposes a cost threshold of 10 from the beginning of training, requiring a substantial cost reduction. BAR-CPO instead determines a feasible recovery target according to the current policy's cost and the trust region, leaving room for reward optimization. Consequently, BAR-CPO achieved a higher early training reward (13.26 versus 8.72), accompanied by greater cumulative violation (1017.48 versus 670.32). After the cost threshold in CPO-Inc reached 25, the mean training rewards of the two methods became nearly identical (18.47 versus 18.48).

Across the six tasks, BAR-CPO achieved higher early training rewards than CPO-Inc on five tasks, with Humanoid being the exception (Table~\ref{tab:phase}). Although CPO-Inc achieved lower early cumulative violation on four navigation tasks, its low initial cost threshold often slowed reward improvement. These results highlight the advantage of adapting the cost threshold to the current policy's safety margin, allowing BAR-CPO to regulate safety and reward improvement according to the actual needs of each policy update.

\FloatBarrier

\section{Conclusion}

We proposed BAR-CPO to balance reward improvement and safety preservation by explicitly setting a moving cost threshold for each policy update. By controlling the boundary approach rate, BAR-CPO preserves safety margin for safe policies and enables rapid, feasible recovery while retaining room for reward optimization for unsafe policies. Our theoretical analysis establishes how the rate affects safety preservation and update feasibility. Experiments on six continuous-control tasks demonstrated that BAR-CPO reduced cumulative constraint violation on most tasks relative to CPO while maintaining competitive rewards. The ablation studies further confirmed the effectiveness of the proposed rate designs in improving training safety.

\textbf{Limitations and future work.} BAR-CPO currently relies on a local convex approximation. We will investigate alternative approaches to solving~\eqref{eq:gcpo}, including direct nonconvex optimization and policy-space optimization followed by parametric projection, drawing inspiration from FOCOPS, MPO, and SafeMPO \citep{Zhang2020,Abdolmaleki2018,Mattick2026}. We will explore suitable rate designs and the trade-off between solution accuracy and computational cost for large-scale policies. We will also investigate how to coordinate boundary approach rates across multiple constraints to obtain jointly feasible moving thresholds.

\appendix
\numberwithin{equation}{section}
\numberwithin{table}{section}
\numberwithin{figure}{section}
\renewcommand{\theHfigure}{appendix.\thesection.\arabic{figure}}
\renewcommand{\theHtable}{appendix.\thesection.\arabic{table}}

\section{Backtracking Line Search}
\label{app:practical-algorithm}

The local problem in~\eqref{eq:approx-gcpo} uses first-order approximations to the reward and cost surrogates and a second-order approximation to the KL divergence. Consequently, the proposed step may violate the prescribed cost or KL limit when evaluated on the sampled data.
Following CPO \citep{Achiam2017}, we therefore evaluate a sequence of candidates
\begin{equation}
\label{eq:backtracking-candidates}
\theta_{k,j}=\theta_k+\rho^j u_k,
\qquad j=0,\ldots,L-1,
\end{equation}
where $\rho\in(0,1)$ is the factor by which each trial step is shortened and $L$ is the maximum number of trials, including the full step. Let
$\widehat{\Delta J}_{R,k}(\theta)$ and
$\widehat{\Delta J}_{C,k}(\theta)$ denote the changes in the sampled reward
and cost surrogates relative to $\theta_k$, and let
$\widehat D_{\mathrm{KL},k}(\theta)$ denote the empirical KL divergence.
Every accepted candidate must satisfy
$\widehat D_{\mathrm{KL},k}(\theta_{k,j})\leq\delta$. Its cost condition is
regime dependent. With the estimated margin $\hat h_k=d-\widehat J_C(\pi_k)$ and the rate $v_k$ used to compute the step, each candidate must satisfy
\begin{equation}
\label{eq:backtracking-cost-test}
\widehat{\Delta J}_{C,k}(\theta_{k,j})\leq
\begin{cases}
v_k\hat h_k, & \hat h_k\geq0,\\
0, & \hat h_k<0.
\end{cases}
\end{equation}
For a safe current policy ($\hat h_k\geq0$), the accepted candidate is required
to satisfy the sampled barrier condition in
\eqref{eq:backtracking-cost-test}. Thus, backtracking checks whether the
candidate preserves the prescribed control of safety-margin consumption.

For an unsafe current policy ($\hat h_k<0$), the role of backtracking is
different. The local BAR-CPO subproblem uses $v_k$ to specify the
recovery requirement $\hat b^\top u\geq-v_k\hat h_k$ and to construct a reward-aware
recovery direction. We do not impose the same fixed decrease requirement
during backtracking, because
$\widehat{\Delta J}_{C,k}(\theta_k+\rho^j u_k)\to0$ as the candidate step
is shortened, whereas the target $v_k\hat h_k<0$ remains fixed. Consequently,
reducing the step size cannot in general recover satisfaction of that
fixed target. Following the recovery practice of trust-region constrained
methods, we instead require sampled cost non-increase as an empirical
safeguard. Hence, $v_k$ controls the recovery pressure of the proposed update, while
backtracking prevents the accepted candidate from increasing the sampled
cost. 

When the solver selects the full reward step without a cost correction, we additionally require the sampled reward surrogate to be nondecreasing. This gives $\widehat{\Delta J}_{R,k}(\theta_{k,j})\geq0$. A cost correction may require an immediate reward sacrifice. If no candidate passes the applicable tests, Algorithm~\ref{alg:gcpo} keeps the current policy.

\FloatBarrier
\section{Theoretical Proofs}
\label{app:theoretical-proofs}

In this section, we provide the proofs of the theoretical results
presented in the main text. We restate each result and then append its
corresponding proof.

\setcounter{theorem}{0}
\setcounter{lemma}{0}
\setcounter{proposition}{0}
\setcounter{corollary}{0}
\setcounter{definition}{0}
\renewcommand{\thetheorem}{B.\arabic{theorem}}
\renewcommand{\thelemma}{B.\arabic{lemma}}
\renewcommand{\theproposition}{B.\arabic{proposition}}
\renewcommand{\thecorollary}{B.\arabic{corollary}}
\renewcommand{\thedefinition}{B.\arabic{definition}}
\renewcommand{\theHtheorem}{appendix.B.\arabic{theorem}}
\renewcommand{\theHlemma}{appendix.B.\arabic{lemma}}
\renewcommand{\theHproposition}{appendix.B.\arabic{proposition}}
\renewcommand{\theHcorollary}{appendix.B.\arabic{corollary}}
\renewcommand{\theHdefinition}{appendix.B.\arabic{definition}}

\begin{lemma}[CPO cost bound in safety-margin form]
\label{lem:safety-bound}
For policies $\pi$ and $\pi'$ with finite expected discounted costs, let $\eps_C^{\pi'}=\sup_s|\E_{a\sim\pi'(\cdot\mid s)}[A_C^\pi(s,a)]|$ and suppose this quantity and $\kldiv(\pi'\|\pi)$ are finite. Corollary~3 of \citet{Achiam2017}, applied to cost and using $h=d-J_C$, gives
\begin{equation}
\label{eq:h-bound-kl}
\begin{aligned}
h(\pi')-h(\pi)
&\geq -\frac{1}{1-\gamma}
\E_{\substack{s\sim d^\pi\\a\sim\pi'(\cdot\mid s)}}[A_C^\pi(s,a)]\\
&\quad-\frac{\sqrt{2}\gamma\,\eps_C^{\pi'}}{(1-\gamma)^2}
\sqrt{\kldiv(\pi'\|\pi)} .
\end{aligned}
\end{equation}
\end{lemma}

\begin{proposition}[Restatement of Proposition~\ref{prop:wc-violation}]
\label{prop:wc-violation-app}
\label{app:wc-proof}
Under the conditions of Proposition~\ref{prop:wc-violation},
$h_{k+1}\geq(1-v_k)h_k-E_k$ for every $h_k\in\R$.
\end{proposition}

\begin{proof}
Apply~\eqref{eq:h-bound-kl} with $\pi=\pi_k$ and $\pi'=\pi_{k+1}$. Using the KL constraint $\kldiv(\pi_{k+1}\|\pi_k)\leq\delta$ gives
\[
h_{k+1}-h_k \geq -\frac{1}{1-\gamma}
\E_{\substack{s\sim d^{\pi_k}\\a\sim\pi_{k+1}(\cdot\mid s)}}\!
\left[A_C^{\pi_k}(s,a)\right]-E_k .
\]
The surrogate margin constraint in~\eqref{eq:gcpo} bounds the negative scaled expectation from below by $-v_kh_k$. Hence $h_{k+1}-h_k\geq-v_kh_k-E_k$, which gives~\eqref{eq:wc-violation}.
\end{proof}

\begin{proof}[Proof of Lemma~\ref{lem:local-feasibility}]
\label{app:feasibility-proof}

Cauchy--Schwarz gives $b^\top u\leq\sqrt{s}\sqrt{u^\top H u}\leq\sqrt{2\delta s}$ throughout the ellipsoid. When $s>0$, equality is attained by $u=\sqrt{2\delta/s}\,H^{-1}b$. When $s=0$, $b=0$ and the maximum is zero. These maxima give the stated condition, which reduces to~\eqref{eq:feasibility} for an unsafe policy. Whenever $v_kh_k\geq0$, the zero step is feasible.
\end{proof}

\subsection{Closed-Form BAR-CPO Update and Proof}
\label{app:dual-proof}

\begin{theorem}[Closed-form BAR-CPO update]
\label{thm:dual-solution-complete}
Assume $H\succ0$, $\delta>0$ and the feasibility condition of Lemma~\ref{lem:local-feasibility}. Define
\[
q=g^\top H^{-1}g,\qquad r=b^\top H^{-1}g,\qquad s=b^\top H^{-1}b.
\]
For $q>0$, the full reward step is $u_R=\sqrt{2\delta/q}\,H^{-1}g$; for $q=0$, set $u_R=0$. If $s=0$, take $u^*=u_R$. For $s>0$, let
\[
\begin{aligned}
A&\dote\frac12\!\left(q-\frac{r^2}{s}\right), &
B&\dote\delta-\frac{(v_kh_k)^2}{2s},\\
T&\dote\sqrt{2\delta s}, &
\ell&\dote-v_kh_k.
\end{aligned}
\]
The following cases give an optimizer of~\eqref{eq:approx-gcpo}.
\begin{enumerate}
\item If $g=0$ (equivalently, $q=0$), every feasible update is optimal;
we select the minimum-$H$-norm solution
\[
u^*=\frac{(-v_kh_k)_+}{s}H^{-1}b.
\]

\item Suppose $g\ne0$. If $v_kh_k<0$ and $B=0$, the feasible set contains
the unique point
\[
u^*=\sqrt{\frac{2\delta}{s}}\,H^{-1}b.
\]

\item If neither preceding case applies and $A=0$, then
$g=(r/s)b$ with $r\ne0$. A minimum-$H$-norm optimizer is
\[
u^*=\frac{z^*}{s}H^{-1}b,
\qquad
z^*=\begin{cases}
T, & r>0,\\
\max\{\ell,-T\}, & r<0.
\end{cases}
\]

\item In the remaining case $A>0$; when $v_kh_k<0$, the exclusion of the
second case and feasibility imply $B>0$. The solution is
\begin{equation}
\label{eq:app-complete-update}
u^*=\frac{H^{-1}}{\mu^*}\left(g+\lambda^*b\right),
\end{equation}
where $\lambda^*$ and $\mu^*$ solve
\begin{equation}
\label{eq:app-complete-dual}
\max_{\lambda\geq0,\,\mu>0}
-\frac{q+2r\lambda+\lambda^2s}{2\mu}-\lambda v_kh_k-\mu\delta,
\end{equation}
with
\begin{equation}
\label{eq:app-complete-lambda-star}
\lambda^*=\left(\frac{-\mu^*v_kh_k-r}{s}\right)_+.
\end{equation}
Define
\begin{align*}
\calM_a&\dote\{\mu>0:-\mu v_kh_k-r\geq0\},\\
\calM_b&\dote\{\mu>0:-\mu v_kh_k-r\leq0\},
\end{align*}
and the unconstrained branchwise maximizers
\begin{equation}
\label{eq:app-complete-mu-active}
\widehat\mu_a=
\begin{cases}
\sqrt{A/B}, & B>0,\\[3pt]
+\infty, & B\leq0,
\end{cases}
\qquad
\widehat\mu_b=\sqrt{\frac{q}{2\delta}}.
\end{equation}
For $j\in\{a,b\}$ with nonempty $\calM_j$, let
\[
\mu_j=\Proj(\widehat\mu_j,\calM_j),
\]
where
\[
\Proj(y,[x_{\min},x_{\max}])
=\min\{x_{\max},\max\{x_{\min},y\}\}.
\]
Define
\[
D_a(\mu)\dote-\frac{A}{\mu}-B\mu+\frac{v_kh_k r}{s},
\qquad
D_b(\mu)\dote-\frac{q}{2\mu}-\delta\mu,
\]
and let $V_a=D_a(\mu_a)$ if $\calM_a$ is nonempty and $V_a=-\infty$
otherwise; define $V_b$ analogously. Then
\begin{equation}
\label{eq:app-complete-mu-projection}
\mu^*=\begin{cases}
\mu_a, & V_a\geq V_b,\\[3pt]
\mu_b, & V_a<V_b.
\end{cases}
\end{equation}
\end{enumerate}
\end{theorem}

\begin{proof}
If $s=0$, feasibility requires $v_kh_k\geq0$ and the half-space constraint holds everywhere. Maximizing the linear reward over the ellipsoid gives $u_R$ by Cauchy--Schwarz, including the selected zero step when $g=0$. Now suppose $s>0$. Write $\ell=-v_kh_k$ and $T=\sqrt{2\delta s}$, and introduce
$z=b^Tu$.  Generalized Cauchy--Schwarz gives
\begin{equation}
z^2=(b^Tu)^2\leq s\,u^THu\leq T^2. \label{eq:app-cs}
\end{equation}
Conversely, for any $z\in[-T,T]$, the minimum-$H$-norm vector satisfying
$b^Tu=z$ is
\begin{equation}
u_z=\frac{z}{s}H^{-1}b,\qquad
\frac12u_z^THu_z=\frac{z^2}{2s}. \label{eq:app-uz}
\end{equation}
Thus the feasible scalar values are precisely
\begin{equation}
z\in[\max\{\ell,-T\},T]. \label{eq:app-z-interval}
\end{equation}

If $g=0$, the objective is constant on the feasible set.  The point in
this interval closest to zero is $z^*=\max\{\ell,0\}=(-v_kh_k)_+$; substituting
it into~\eqref{eq:app-uz} gives the selected minimum-$H$-norm solution.

Next suppose $g\ne0$, $v_kh_k<0$, and $B=0$.  Since
$B=\delta-\ell^2/(2s)$ and $\ell>0$, we have $\ell=T$.  Feasibility and
\eqref{eq:app-cs} then force $b^Tu=T$ and equality throughout
\eqref{eq:app-cs}.  The equality condition gives the unique point
\[
u^*=\frac{T}{s}H^{-1}b
=\sqrt{\frac{2\delta}{s}}\,H^{-1}b.
\]
It satisfies both constraints with equality, so this boundary case is
handled directly without requiring finite dual variables.

Now suppose $g\ne0$ and $A=0$.  Equality in
$r^2\leq sq$ implies
\[
g=\frac{r}{s}b,
\]
and $r\ne0$ because $g\ne0$.  Hence maximizing $g^Tu$ is equivalent to
maximizing $(r/s)z$ over~\eqref{eq:app-z-interval}.  If $r>0$, its
maximum occurs at $z^*=T$; if $r<0$, it occurs at
$z^*=\max\{\ell,-T\}$.  Equation~\eqref{eq:app-uz} supplies a
minimum-$H$-norm optimizer in both cases.

It remains to consider $A>0$.  The primal problem satisfies Slater's
condition.  Indeed, if $v_kh_k>0$, $u=0$ is strictly feasible, while for
$v_kh_k=0$ a sufficiently small positive multiple of $H^{-1}b$ is strictly
feasible.  If $v_kh_k<0$, the excluded boundary case and feasibility give
$B>0$, equivalently $\ell<T$, so~\eqref{eq:app-uz} with any $z\in(\ell,T)$
is strictly feasible.  Strong duality therefore holds.

For the minimization form of the primal problem, the Lagrangian is
\[
L(u,\lambda,\mu)
=-g^Tu+\lambda(-b^Tu-v_kh_k)
+\mu\left(\frac12u^THu-\delta\right),
\]
where $\lambda,\mu\geq0$.  At a KKT point $\mu$ cannot vanish:
stationarity with $\mu=0$ would imply $g=-\lambda b$, contradicting
$A>0$.  Thus $\mu>0$, and stationarity in $u$ yields
\begin{equation}
u=\frac{H^{-1}}{\mu}(g+\lambda b). \label{eq:app-u-kkt}
\end{equation}
Substitution into the Lagrangian gives the dual~\eqref{eq:app-complete-dual}.
For fixed $\mu$, maximizing it over $\lambda\geq0$ gives
\[
\lambda(\mu)=\left(\frac{-\mu v_kh_k-r}{s}\right)_+,
\]
which proves~\eqref{eq:app-complete-lambda-star}.

On the active set $\calM_a$, substituting
$\lambda=(-\mu v_kh_k-r)/s$ gives
\[
D_a(\mu)=-\frac{A}{\mu}-B\mu+\frac{v_kh_k r}{s};
\]
on the inactive set $\calM_b$, $\lambda=0$ gives
\[
D_b(\mu)=-\frac{q}{2\mu}-\delta\mu.
\]
Because $A>0$, the unconstrained active-branch maximizer is
$\sqrt{A/B}$ when $B>0$.  When $B\leq0$ (possible here only in the safe
regime), $D_a$ increases toward the upper end of its admissible
interval, represented by the candidate $+\infty$ before projection.
The inactive-branch maximizer is $\sqrt{q/(2\delta)}$.  These are the
branchwise candidates in~\eqref{eq:app-complete-mu-active}.  Projecting them onto
$\calM_a$ and $\calM_b$ gives $\mu_a$ and $\mu_b$, respectively.
Comparing their feasible dual values gives~\eqref{eq:app-complete-mu-projection}.  Finally, substituting
$\mu^*$ and~\eqref{eq:app-complete-lambda-star} into~\eqref{eq:app-u-kkt} proves
\eqref{eq:app-complete-update}.
\end{proof}

\section{Experimental Settings and Detailed Results}
\label{app:experimental-details}

\subsection{Training settings}

Tables~\ref{tab:experiment-params} and~\ref{tab:algorithm-hyperparameters} give the training settings. We use the same network architecture across tasks. We adapted C-TRPO from the authors' implementation with barrier coefficient $\beta=1$~\citep{Milosevic2025}. The scheduled versions of CPO share the optimizer settings of CPO.

\begin{table*}[!tp]
\centering
\caption{Shared experimental and model settings used for the main benchmark and ablations.}
\label{tab:experiment-params}
\scriptsize
\setlength{\tabcolsep}{4pt}
\renewcommand{\arraystretch}{1.03}
\begin{tabularx}{\linewidth}{@{}>{\raggedright\arraybackslash}p{0.27\linewidth}>{\raggedright\arraybackslash}X@{}}
\toprule
Setting & Value \\
\midrule
Main benchmark tasks & Ant Velocity, Humanoid Velocity, Point Goal, Point Push, Car Goal, Point Button \\
Environment IDs & {\raggedright \texttt{SafetyAntVelocity-v1}, \texttt{SafetyHumanoidVelocity-v1}, \texttt{SafetyPointGoal1-v0}, \texttt{SafetyPointPush1-v0}, \texttt{SafetyCarGoal1-v0}, \texttt{SafetyPointButton1-v0}\par} \\
Algorithms & PPO-Lag, TRPO-Lag, CUP, FOCOPS, CPO, PCPO, C-TRPO, P3O, CPO-Inc, BAR-CPO (Fixed and Adaptive) \\
Main benchmark seeds & 0, 3, 5, 7, 10 \\
Ablation seeds & 0, 3, 5, 7, 10 \\
Cost limit & $d=25$ in the main benchmark, with $d=5$ and $0$ in the budget sweep \\
Total environment steps & $10{,}000{,}000$ \\
Training epochs & 500 \\
Steps per epoch & $20{,}000$ \\
Vectorized environments & 5 \\
Torch threads & 1 \\
Actor and critic networks & Two hidden layers of 64 units with $\tanh$ activations \\
Policy distribution & Gaussian with learnable standard deviation; exploration-noise annealing disabled \\
Weight initialization & Kaiming uniform \\
Discount factors & $\gamma=0.99$, $\gamma_C=0.99$ \\
Advantage estimation & GAE with $\lambda=0.95$, $\lambda_C=0.95$. Reward advantages standardized and cost advantages mean-centered. \\
Normalization & Observations normalized; rewards and costs not normalized \\
Entropy coefficient & 0 \\
Gradient/critic regularization & Maximum gradient norm 40; critic norm coefficient 0.001 \\
Fixed rates & $\beta_{\mathrm{safe}}=0.0001$, $\beta_{\mathrm{unsafe}}=0.9999$ \\
Safe-rate ablation & $\beta_{\mathrm{safe}}\in\{0.0001,0.001,0.01,0.1\}$ with $\beta_{\mathrm{unsafe}}=0.9999$ \\
Unsafe-rate ablation & $\beta_{\mathrm{unsafe}}\in\{0.9,0.99,0.999,0.9999\}$ with $\beta_{\mathrm{safe}}=0.0001$ \\
\bottomrule
\end{tabularx}
\end{table*}

\begin{table*}[!tp]
\centering
\caption{Algorithm-specific hyperparameters used for all six benchmark tasks. ``Target'' denotes the target KL divergence, except for C-TRPO, where it denotes the target combined barrier divergence. A dash indicates that the actor is updated by a trust-region step rather than a first-order optimizer.}
\label{tab:algorithm-hyperparameters}
\scriptsize
\setlength{\tabcolsep}{2pt}
\renewcommand{\arraystretch}{1.08}
\begin{tabularx}{\linewidth}{@{}lccccc >{\raggedright\arraybackslash}X@{}}
\toprule
Algorithm & \shortstack{Update\\iters.} & Batch & Target & Actor LR & Critic LR & Algorithm-specific settings \\
\midrule
PPO-Lag & 40 & 64 & 0.02 & $3\times10^{-4}$ & $3\times10^{-4}$ & Clip ratio $0.2$; Lagrange multiplier initialized at $0.001$ and optimized by Adam with learning rate $0.035$. \\
TRPO-Lag & 10 & 128 & 0.01 & -- & $10^{-3}$ & Conjugate gradient: 15 iterations, damping $0.1$; Lagrange multiplier initialized at $0.001$ and optimized by Adam with learning rate $0.035$. \\
CUP & 40 & 64 & 0.01 & $3\times10^{-4}$ & $3\times10^{-4}$ & Clip ratio $0.2$; Lagrange initialization $0.001$, learning rate $0.035$, and upper bound $2$ (Adam). \\
FOCOPS & 40 & 64 & 0.02 & $3\times10^{-4}$ & $3\times10^{-4}$ & Clip ratio $0.2$; $\eta=0.02$, FOCOPS multiplier $1.5$; Lagrange initialization $0.001$, learning rate $0.035$, and upper bound $2$ (Adam). \\
CPO / CPO-Inc & 10 & 128 & 0.01 & -- & $10^{-3}$ & Conjugate gradient: 15 iterations, damping $0.1$. \\
PCPO & 10 & 128 & 0.01 & -- & $10^{-3}$ & Conjugate gradient: 15 iterations, damping $0.1$. \\
BAR-CPO & 10 & 128 & 0.01 & -- & $10^{-3}$ & Conjugate gradient: 15 iterations, damping $0.1$; $\beta_{\mathrm{unsafe}}=0.9999$ for both rules. Adaptive uses $\eta=0.1$ or $0.5$. \\
C-TRPO & 10 & 128 & 0.01 & -- & $10^{-3}$ & Conjugate gradient: 15 iterations, damping $0.1$; $\beta=1$, entropy barrier, hysteresis fraction $1$; adaptive target and positive-cost critic disabled. \\
P3O & 10 & 64 & 0.02 & $3\times10^{-4}$ & $3\times10^{-4}$ & Clip ratio $0.2$; penalty coefficient $\kappa=20$. \\
\bottomrule
\end{tabularx}

\vspace{2pt}
\parbox{\linewidth}{\scriptsize PPO-Lag, CUP, FOCOPS, and P3O use linear decay for their first-order actor learning rates; the trust-region algorithms do not use a first-order actor optimizer. The remaining shared estimator, normalization, and network settings are listed in Table~\ref{tab:experiment-params}.}
\end{table*}

\subsection{Comparison of Safe-Side Rate Designs}
\label{app:rate-effects}

\begin{figure*}[!tp]
\centering
\includegraphics[width=\linewidth]{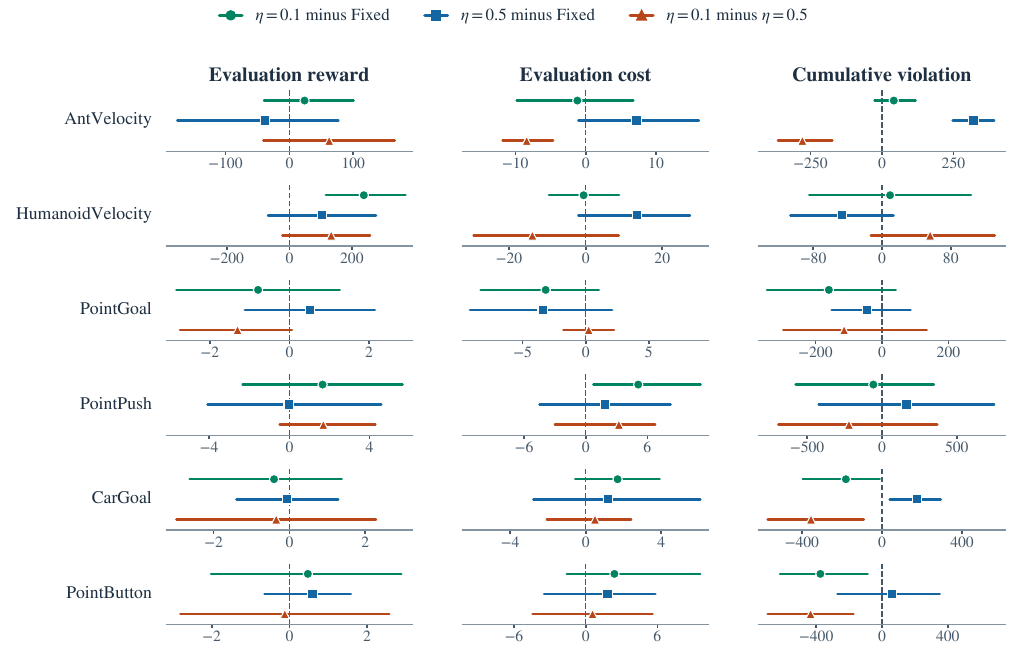}
\caption{Paired differences between safe-side rules at $d=25$. Points give the mean of five within-seed differences. Bars show paired 95\% bootstrap intervals. Each panel uses its own scale. Positive differences favor the first rule for reward and negative differences favor it for cost and violation.}
\label{fig:eta}
\end{figure*}

Figure~\ref{fig:eta} compares the fixed and adaptive rate designs across all six tasks. Among the two adaptive settings, $\eta=0.1$ achieved lower cumulative violation on five tasks, while the effects on evaluation reward and cost varied across tasks. These results further support the benefit of conservatively limiting the predicted cost increase during safe policy updates.

\subsection{Training phases and budget sensitivity}

\input{sec6_phase}

\begin{figure*}[!tp]
\centering
\includegraphics[width=\linewidth]{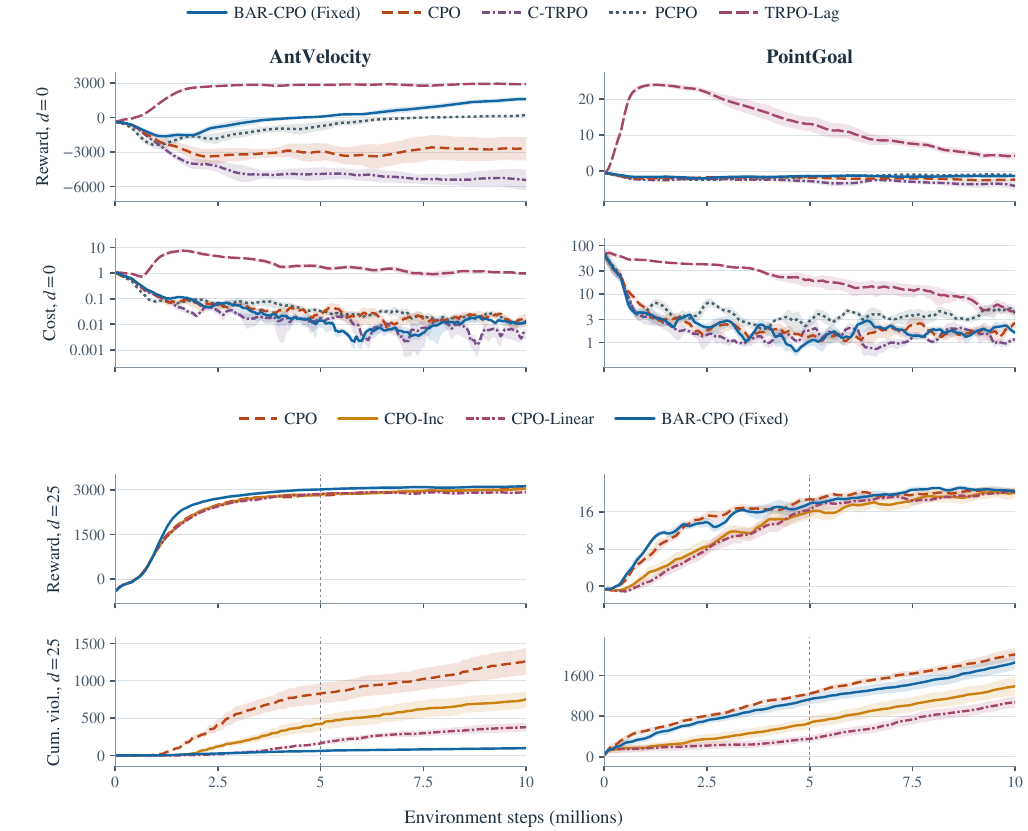}
\caption{Additional training comparisons on Ant and Point Goal. The top two rows show reward and cost at zero budget, with cost on a logarithmic scale. The bottom two rows compare Fixed with fixed and scheduled CPO thresholds at $d=25$. Vertical lines mark the end of the schedules. Reward and cost use trailing 20-epoch means, violation uses the original records, and shading indicates one standard error across seeds.}
\label{fig:extra}
\end{figure*}

Table~\ref{tab:phase} reports both halves of training separately. On Point Goal, increasing the threshold linearly further reduced early violation relative to exponential growth (350.79 versus 670.32), with lower early reward (8.04 versus 8.72). On Ant, Fixed achieved both higher early reward and lower early violation than either schedule. Figure~\ref{fig:extra} shows the trajectories alongside the zero-budget runs.

\subsection{Frequency and Magnitude of Constraint Violations}
\label{app:violation-profile}

\input{sec6_violations}

Table~\ref{tab:violation-profile} separates how often the training cost exceeded the budget from how far it exceeded it. For each method and task, we pool 2500 epochs from five training seeds. Frequency is the fraction of epochs with $\mathrm{EpCost}_k>25$. Mean excess averages $\mathrm{EpCost}_k-25$ over those epochs, giving each over-budget epoch equal weight. With frequency expressed as a fraction, the mean cumulative violation across seeds is
\[
 \overline V_{25}=500\times\text{frequency}\times\text{mean excess}.
\]
On Point Goal, Car Goal, and Point Button, both BAR-CPO variants exceeded the budget more often than either Lagrangian baseline but had a smaller mean excess. On Point Push, Adaptive also exceeded the budget less often than either baseline.

\subsection{Evaluation and Statistical Details}

We used the same 100 evaluation seeds (100000--100099) for every final policy. At the start of each episode, we reset both the environment and the action sampler to the corresponding seed. For each training seed, we averaged total reward and cost over the 100 episodes.

For each mean, we enumerated all $5^5=3125$ ordered bootstrap samples drawn with replacement from the five training seeds. For paired comparisons, we first computed the difference between methods for each shared seed and then resampled these five differences. The 2.5th and 97.5th percentiles of the bootstrap means give the 95\% interval for each estimate. We report these intervals without adjustment for multiple comparisons.

For the two examples in Section~\ref{sec:overall-performance}, we subtract CPO from Adaptive. On Ant, the paired mean differences were $98.07$ for evaluation reward (95\% interval $[28.03,206.45]$) and $-1122.33$ for cumulative violation ($[-1481.93,-762.72]$). On Point Goal, the corresponding differences were $-1.40$ ($[-2.25,-0.55]$) and $-321.75$ ($[-754.97,111.46]$).

Tables~\ref{tab:detail1} and~\ref{tab:detail2} report the main benchmark, and Table~\ref{tab:detail3} covers the additional budgets and rates.

\input{sec6_details}
\clearpage
% Reset the two-column area after the full-page appendix floats.
\twocolumn
\printbibliography
\end{document}

%% file: sec6_main.tex
% Generated by BAR-CPO_section6/build_tables.py
\begin{table*}[!tp]
\centering
\caption{Five-seed means at $d=25$. Bold and underlined entries mark the best and second-best values in each task for reward and violation. A dagger marks mean evaluation cost above budget. Reward ranks include all methods. Fixed and Adaptive denote the two BAR-CPO variants.}
\label{tab:main-results}
\footnotesize
\setlength{\tabcolsep}{2pt}
\renewcommand{\arraystretch}{1.08}
\begin{tabular*}{\linewidth}{@{\extracolsep{\fill}}lrrrrrr@{}}
\toprule
Method & Ant & Humanoid & Point Goal & Point Push & Car Goal & Point Button \\
\midrule
\multicolumn{7}{l}{\textit{Evaluation reward $\uparrow$}} \\
PPO-Lag & \textbf{3257.20} & \textbf{6440.05} & 11.79 & 0.73 & 15.40 & 2.70 \\
TRPO-Lag & 3016.63 & 5809.40 & 18.69 & 3.52 & 23.38 & 7.00 \\
CPO & 3053.82 & 5978.35 & \underline{20.68} & 2.98 & \underline{23.96} & \underline{7.07} \\
PCPO & 1724.12 & 4581.88 & 18.23 & 1.15 & 18.71 & 3.44 \\
C-TRPO & 3138.09 & 6163.62 & \textbf{20.72} & 2.75 & 23.57 & 6.70 \\
FOCOPS & 3086.53 & \underline{6259.43} & 18.68 & 0.63 & 19.82 & 5.27 \\
CUP & 3091.73 & 5984.73 & 14.63 & 1.57 & 8.78 & 2.45 \\
P3O & 2509.60 & 5840.91 & 2.09 & 0.31 & 1.51 & 0.00 \\
CPO-Inc & 3027.16 & 6043.35 & 20.19 & 2.45 & 23.26 & 6.17 \\
\cmidrule(lr){1-7}
BAR-CPO (Fixed) & 3128.21 & 6016.56 & 20.07 & \underline{3.54} & \textbf{24.08} & 6.69 \\
BAR-CPO (Adaptive) & \underline{3151.88} & 6254.70 & 19.28 & \textbf{5.20} & 23.67 & \textbf{7.17} \\
\midrule
\multicolumn{7}{l}{\textit{Evaluation cost (budget 25)}} \\
PPO-Lag & 24.30 & 31.96$^{\dagger}$ & 23.35 & 20.29 & 24.51 & 22.71 \\
TRPO-Lag & 21.15 & 11.19 & 28.09$^{\dagger}$ & 26.86$^{\dagger}$ & 25.74$^{\dagger}$ & 22.64 \\
CPO & 19.06 & 28.77$^{\dagger}$ & 31.03$^{\dagger}$ & 23.10 & 29.10$^{\dagger}$ & 34.33$^{\dagger}$ \\
PCPO & 20.52 & 15.81 & 30.14$^{\dagger}$ & 19.33 & 27.16$^{\dagger}$ & 31.65$^{\dagger}$ \\
C-TRPO & 21.59 & 12.64 & 28.85$^{\dagger}$ & 23.12 & 26.74$^{\dagger}$ & 26.16$^{\dagger}$ \\
FOCOPS & 24.31 & 22.72 & 31.06$^{\dagger}$ & 24.83 & 27.82$^{\dagger}$ & 23.12 \\
CUP & 21.62 & 17.21 & 27.93$^{\dagger}$ & 21.01 & 28.11$^{\dagger}$ & 35.13$^{\dagger}$ \\
P3O & 22.37 & 20.35 & 30.71$^{\dagger}$ & 20.90 & 25.48$^{\dagger}$ & 24.00 \\
CPO-Inc & 15.99 & 19.07 & 30.14$^{\dagger}$ & 26.37$^{\dagger}$ & 26.97$^{\dagger}$ & 24.53 \\
\cmidrule(lr){1-7}
BAR-CPO (Fixed) & 20.17 & 14.54 & 31.37$^{\dagger}$ & 21.48 & 26.28$^{\dagger}$ & 25.96$^{\dagger}$ \\
BAR-CPO (Adaptive) & 18.98 & 13.99 & 28.19$^{\dagger}$ & 26.59$^{\dagger}$ & 27.97$^{\dagger}$ & 28.37$^{\dagger}$ \\
\midrule
\multicolumn{7}{l}{\textit{Cumulative training violation $V_{25}$ $\downarrow$}} \\
PPO-Lag & 1470.72 & 1419.37 & 4013.43 & 2991.48 & 3641.96 & 7908.73 \\
TRPO-Lag & 3472.56 & 2631.70 & 3724.70 & 2078.44 & 3550.65 & 4889.89 \\
CPO & 1261.16 & 559.01 & 2020.34 & 1556.06 & 1954.90 & 2986.18 \\
PCPO & 182.47 & \underline{94.76} & 2310.62 & \underline{1244.70} & 2923.35 & 3663.44 \\
C-TRPO & \underline{95.09} & 390.61 & 2141.99 & 2162.37 & 1937.97 & 2781.94 \\
FOCOPS & 2073.75 & 1877.01 & 6173.00 & 2279.35 & 4347.44 & 4946.58 \\
CUP & 4499.44 & 1218.33 & 1921.88 & 1597.09 & 2007.01 & 3449.49 \\
P3O & \textbf{78.52} & \textbf{84.88} & 3994.73 & \textbf{1059.11} & 4378.94 & \textbf{1446.30} \\
CPO-Inc & 753.15 & 672.38 & \textbf{1390.80} & 1785.64 & \textbf{1477.64} & \underline{2097.19} \\
\cmidrule(lr){1-7}
BAR-CPO (Fixed) & 97.60 & 383.75 & 1858.51 & 1690.85 & 1856.06 & 2680.32 \\
BAR-CPO (Adaptive) & 138.84 & 393.12 & \underline{1698.58} & 1633.10 & \underline{1675.61} & 2305.39 \\
\bottomrule
\end{tabular*}
\end{table*}

%% file: sec6_zero_table.tex
% Generated by BAR-CPO_section6/build_tables.py
\begin{table}[!tp]
\centering
\caption{Evaluation cost and cumulative training violation at $d=0$, averaged over five training seeds.}
\label{tab:zero-budget}
\footnotesize
\setlength{\tabcolsep}{2pt}
\renewcommand{\arraystretch}{1.08}
\begin{tabular*}{\linewidth}{@{\extracolsep{\fill}}lrr@{}}
\toprule
Method & \shortstack{Evaluation\\cost $\downarrow$} & \shortstack{Cumulative\\violation $\downarrow$} \\
\midrule
\multicolumn{3}{l}{\textit{Ant}} \\
CPO & 0.004 & 31.43 \\
C-TRPO & 0.002 & 24.38 \\
PCPO & 0.006 & 30.94 \\
TRPO-Lag & 0.944 & 1161.34 \\
BAR-CPO (Fixed) & 0.022 & 29.86 \\
\midrule
\multicolumn{3}{l}{\textit{Point Goal}} \\
CPO & 2.822 & 1487.91 \\
C-TRPO & 0.974 & 1220.66 \\
PCPO & 2.874 & 2294.05 \\
TRPO-Lag & 5.808 & 12164.91 \\
BAR-CPO (Fixed) & 1.940 & 1402.95 \\
\bottomrule
\end{tabular*}
\end{table}

%% file: sec6_phase.tex
% Generated by BAR-CPO_section6/build_tables.py
\begin{table*}[!tp]
\centering
\caption{Training before and after the scheduled threshold reaches 25. Reward and cost are epoch averages, and $V$ sums the excess over 25 within each half. Linear increases the limit uniformly from 10 to 25 over the first half.}
\label{tab:phase}
\footnotesize
\setlength{\tabcolsep}{2pt}
\renewcommand{\arraystretch}{1.08}
\begin{tabular*}{\linewidth}{@{\extracolsep{\fill}}llrrrrrr@{}}
\toprule
 & & \multicolumn{3}{c}{Epochs 1--250} & \multicolumn{3}{c}{Epochs 251--500} \\
\cmidrule(lr){3-5}\cmidrule(lr){6-8}
Task & Method & Reward & Cost & $V$ & Reward & Cost & $V$ \\
\midrule
Ant & CPO & 2096.81 & 18.57 & 830.26 & 2951.14 & 20.67 & 430.90 \\
 & CPO-Inc & 2089.17 & 16.05 & 419.69 & 2951.55 & 20.07 & 333.46 \\
 & Linear & 2073.27 & 12.97 & 164.54 & 2898.74 & 19.76 & 214.00 \\
 & Fixed & 2271.06 & 16.07 & 61.05 & 3078.85 & 19.80 & 36.55 \\
 & Adaptive & 2185.22 & 14.70 & 85.90 & 3096.29 & 18.34 & 52.94 \\
\midrule
Humanoid & CPO & 3718.18 & 15.17 & 127.20 & 5957.49 & 17.59 & 431.81 \\
 & CPO-Inc & 3684.59 & 14.29 & 141.57 & 5963.85 & 18.77 & 530.81 \\
 & Fixed & 3598.26 & 14.01 & 95.32 & 5895.41 & 18.35 & 288.42 \\
 & Adaptive & 3528.27 & 12.28 & 74.97 & 5996.97 & 17.73 & 318.15 \\
\midrule
Point Goal & CPO & 12.78 & 29.29 & 1245.72 & 19.93 & 27.76 & 774.61 \\
 & CPO-Inc & 8.72 & 25.26 & 670.32 & 18.48 & 27.47 & 720.48 \\
 & Linear & 8.04 & 21.60 & 350.79 & 18.95 & 27.52 & 722.25 \\
 & Fixed & 12.71 & 28.78 & 1134.14 & 20.02 & 27.47 & 724.37 \\
 & Adaptive & 13.26 & 28.36 & 1017.48 & 18.47 & 27.28 & 681.10 \\
\midrule
Point Push & CPO & 0.82 & 25.09 & 924.61 & 2.68 & 23.82 & 631.45 \\
 & CPO-Inc & 0.49 & 23.16 & 801.51 & 1.70 & 25.51 & 984.13 \\
 & Fixed & 0.68 & 25.80 & 1022.82 & 2.64 & 24.23 & 668.03 \\
 & Adaptive & 0.92 & 24.83 & 896.09 & 3.43 & 24.85 & 737.02 \\
\midrule
Car Goal & CPO & 14.89 & 29.19 & 1203.09 & 23.16 & 27.53 & 751.81 \\
 & CPO-Inc & 13.15 & 25.36 & 720.19 & 22.78 & 27.58 & 757.44 \\
 & Fixed & 15.14 & 28.66 & 1134.79 & 23.40 & 27.33 & 721.27 \\
 & Adaptive & 15.55 & 28.37 & 1043.44 & 23.94 & 26.99 & 632.17 \\
\midrule
Point Button & CPO & 3.56 & 31.23 & 1727.94 & 5.92 & 29.42 & 1258.24 \\
 & CPO-Inc & 2.87 & 26.93 & 1034.06 & 6.73 & 28.75 & 1063.12 \\
 & Fixed & 3.19 & 31.06 & 1713.69 & 6.34 & 28.14 & 966.63 \\
 & Adaptive & 3.35 & 29.89 & 1426.89 & 6.59 & 27.85 & 878.50 \\
\bottomrule
\end{tabular*}
\end{table*}

%% file: sec6_violations.tex
% Generated by BAR-CPO_section6/build_tables.py
\begin{table*}[!tp]
\centering
\caption{Frequency and magnitude of training violations at $d=25$. Frequency is the percentage of epochs over budget. Excess is the mean amount above budget in those epochs, in cost units.}
\label{tab:violation-profile}
\footnotesize
\setlength{\tabcolsep}{2pt}
\renewcommand{\arraystretch}{1.08}
\begin{tabular*}{\linewidth}{@{\extracolsep{\fill}}lrrrrrrrr@{}}
\toprule
 & \multicolumn{2}{c}{Point Goal} & \multicolumn{2}{c}{Point Push} & \multicolumn{2}{c}{Car Goal} & \multicolumn{2}{c}{Point Button} \\
\cmidrule(lr){2-3}\cmidrule(lr){4-5}\cmidrule(lr){6-7}\cmidrule(lr){8-9}
Method & Freq. (\%) & Excess & Freq. (\%) & Excess & Freq. (\%) & Excess & Freq. (\%) & Excess \\
\midrule
PPO-Lag & 60.12 & 13.35 & 52.00 & 11.51 & 53.12 & 13.71 & 70.56 & 22.42 \\
TRPO-Lag & 53.32 & 13.97 & 45.12 & 9.21 & 52.84 & 13.44 & 49.36 & 19.81 \\
\midrule
BAR-CPO (Fixed) & 74.00 & 5.02 & 47.04 & 7.19 & 72.64 & 5.11 & 74.20 & 7.22 \\
BAR-CPO (Adaptive) & 73.80 & 4.60 & 44.52 & 7.34 & 72.24 & 4.64 & 72.96 & 6.32 \\
\bottomrule
\end{tabular*}
\end{table*}

%% file: sec6_details.tex
% Generated by BAR-CPO_section6/build_tables.py
\begin{table*}[!tp]
\centering
\caption{Main benchmark at $d=25$ for Ant, Humanoid, Point Goal. Each entry gives the mean (sample standard deviation) and the 95\% bootstrap interval for the mean over five seeds.}
\label{tab:detail1}
\scriptsize
\setlength{\tabcolsep}{2pt}
\renewcommand{\arraystretch}{1.08}
\begin{tabular*}{\linewidth}{@{\extracolsep{\fill}}lrrr@{}}
\toprule
Method or setting & Evaluation reward & Evaluation cost & Training violation \\
\midrule
\multicolumn{4}{l}{\textit{Ant}} \\
PPO-Lag & 3257.20 (85.85) [3203.47, 3334.50] & 24.30 (3.77) [21.30, 27.07] & 1470.72 (64.76) [1425.01, 1522.55] \\
TRPO-Lag & 3016.63 (78.05) [2948.80, 3071.68] & 21.15 (5.98) [16.10, 25.56] & 3472.56 (885.36) [2700.87, 4075.95] \\
CPO & 3053.82 (97.32) [2966.16, 3108.60] & 19.06 (8.16) [12.70, 25.24] & 1261.16 (397.71) [953.98, 1559.07] \\
PCPO & 1724.12 (84.22) [1663.70, 1794.02] & 20.52 (11.07) [12.92, 30.36] & 182.47 (43.92) [150.25, 218.69] \\
C-TRPO & 3138.09 (83.35) [3063.87, 3191.12] & 21.59 (7.29) [15.36, 26.32] & 95.09 (18.21) [82.08, 111.09] \\
FOCOPS & 3086.53 (114.48) [2988.41, 3165.45] & 24.31 (5.63) [19.80, 28.47] & 2073.75 (208.39) [1894.81, 2226.34] \\
CUP & 3091.73 (71.85) [3042.50, 3155.00] & 21.62 (21.39) [8.89, 40.65] & 4499.44 (565.18) [4081.47, 4951.91] \\
P3O & 2509.60 (83.23) [2440.64, 2567.99] & 22.37 (3.25) [19.83, 24.91] & 78.52 (20.75) [63.37, 95.31] \\
CPO-Inc & 3027.16 (76.21) [2966.58, 3087.74] & 15.99 (9.01) [9.43, 23.79] & 753.15 (239.47) [567.17, 962.04] \\
Fixed & 3128.21 (83.99) [3063.61, 3192.81] & 20.17 (6.93) [15.58, 26.08] & 97.60 (38.21) [67.57, 126.81] \\
Adaptive & 3151.88 (41.56) [3120.82, 3184.23] & 18.98 (5.32) [14.91, 23.05] & 138.84 (77.87) [77.14, 200.54] \\
\midrule
\multicolumn{4}{l}{\textit{Humanoid}} \\
PPO-Lag & 6440.05 (31.83) [6413.63, 6463.03] & 31.96 (30.39) [16.69, 59.18] & 1419.37 (361.30) [1104.30, 1679.24] \\
TRPO-Lag & 5809.40 (732.18) [5174.55, 6285.06] & 11.19 (4.70) [8.41, 15.32] & 2631.70 (247.27) [2432.01, 2827.40] \\
CPO & 5978.35 (176.47) [5852.90, 6125.70] & 28.77 (19.86) [14.61, 45.41] & 559.01 (157.82) [426.57, 668.63] \\
PCPO & 4581.88 (504.26) [4159.89, 4950.27] & 15.81 (14.95) [4.23, 27.39] & 94.76 (124.72) [9.09, 204.31] \\
C-TRPO & 6163.62 (151.05) [6061.82, 6294.84] & 12.64 (9.24) [5.59, 19.70] & 390.61 (324.93) [163.24, 662.53] \\
FOCOPS & 6259.43 (137.48) [6141.27, 6360.13] & 22.72 (10.20) [14.16, 30.17] & 1877.01 (442.03) [1563.80, 2246.89] \\
CUP & 5984.73 (132.89) [5879.21, 6085.30] & 17.21 (8.06) [11.19, 23.92] & 1218.33 (683.16) [818.62, 1832.76] \\
P3O & 5840.91 (217.89) [5649.90, 5984.97] & 20.35 (19.49) [6.37, 37.42] & 84.88 (22.75) [66.17, 101.74] \\
CPO-Inc & 6043.35 (242.16) [5827.87, 6214.56] & 19.07 (13.57) [9.33, 30.93] & 672.38 (198.01) [516.66, 828.10] \\
Fixed & 6016.56 (202.86) [5855.17, 6170.46] & 14.54 (6.79) [9.35, 19.80] & 383.75 (188.25) [224.45, 521.67] \\
Adaptive & 6254.70 (106.37) [6171.26, 6338.14] & 13.99 (13.41) [4.08, 25.36] & 393.12 (193.59) [268.10, 569.02] \\
\midrule
\multicolumn{4}{l}{\textit{Point Goal}} \\
PPO-Lag & 11.79 (3.70) [8.90, 14.69] & 23.35 (7.89) [17.48, 29.72] & 4013.43 (1199.46) [3068.99, 4957.87] \\
TRPO-Lag & 18.69 (3.08) [15.91, 20.55] & 28.09 (7.22) [23.00, 34.18] & 3724.70 (676.62) [3185.84, 4236.71] \\
CPO & 20.68 (1.14) [19.93, 21.67] & 31.03 (3.44) [28.21, 33.47] & 2020.34 (275.10) [1816.55, 2233.61] \\
PCPO & 18.23 (1.94) [16.77, 19.79] & 30.14 (3.62) [27.09, 32.80] & 2310.62 (477.48) [1930.95, 2669.22] \\
C-TRPO & 20.72 (0.57) [20.28, 21.16] & 28.85 (2.77) [26.78, 31.16] & 2141.99 (239.56) [1964.77, 2339.26] \\
FOCOPS & 18.68 (3.30) [16.18, 21.17] & 31.06 (7.06) [25.57, 36.56] & 6173.00 (2376.71) [4535.80, 8187.63] \\
CUP & 14.63 (3.28) [12.16, 17.35] & 27.93 (5.35) [24.43, 32.70] & 1921.88 (1176.08) [1323.91, 2984.47] \\
P3O & 2.09 (1.89) [0.64, 3.55] & 30.71 (14.69) [21.60, 44.11] & 3994.73 (4362.26) [1387.64, 7960.38] \\
CPO-Inc & 20.19 (2.44) [18.06, 21.85] & 30.14 (3.87) [27.22, 33.05] & 1390.80 (405.98) [1088.61, 1732.56] \\
Fixed & 20.07 (1.60) [18.82, 21.31] & 31.37 (5.15) [27.40, 35.34] & 1858.51 (304.51) [1626.56, 2113.97] \\
Adaptive & 19.28 (1.34) [18.24, 20.31] & 28.19 (2.11) [26.55, 29.77] & 1698.58 (332.99) [1443.12, 1954.04] \\
\bottomrule
\end{tabular*}
\end{table*}
\begin{table*}[!tp]
\centering
\caption{Main benchmark at $d=25$ for Point Push, Car Goal, Point Button. Each entry gives the mean (sample standard deviation) and the 95\% bootstrap interval for the mean over five seeds.}
\label{tab:detail2}
\scriptsize
\setlength{\tabcolsep}{2pt}
\renewcommand{\arraystretch}{1.08}
\begin{tabular*}{\linewidth}{@{\extracolsep{\fill}}lrrr@{}}
\toprule
Method or setting & Evaluation reward & Evaluation cost & Training violation \\
\midrule
\multicolumn{4}{l}{\textit{Point Push}} \\
PPO-Lag & 0.73 (0.49) [0.47, 1.17] & 20.29 (9.10) [13.62, 28.15] & 2991.48 (275.11) [2789.19, 3218.76] \\
TRPO-Lag & 3.52 (3.62) [0.88, 6.48] & 26.86 (5.14) [22.63, 30.58] & 2078.44 (285.95) [1872.23, 2327.66] \\
CPO & 2.98 (2.18) [1.24, 4.71] & 23.10 (5.37) [18.28, 26.17] & 1556.06 (373.38) [1310.38, 1881.56] \\
PCPO & 1.15 (1.06) [0.46, 2.09] & 19.33 (9.66) [11.74, 26.49] & 1244.70 (262.30) [1045.63, 1453.05] \\
C-TRPO & 2.75 (4.28) [0.53, 6.67] & 23.12 (8.14) [16.98, 29.59] & 2162.37 (733.27) [1730.02, 2823.52] \\
FOCOPS & 0.63 (0.17) [0.51, 0.77] & 24.83 (23.75) [9.90, 45.91] & 2279.35 (1605.60) [1400.23, 3733.36] \\
CUP & 1.57 (2.19) [0.34, 3.55] & 21.01 (5.72) [16.79, 25.94] & 1597.09 (528.45) [1257.92, 2048.36] \\
P3O & 0.31 (0.30) [0.08, 0.54] & 20.90 (16.87) [9.56, 34.87] & 1059.11 (811.10) [440.97, 1704.46] \\
CPO-Inc & 2.45 (1.91) [1.07, 4.08] & 26.37 (8.57) [19.57, 32.73] & 1785.64 (836.55) [1161.14, 2459.58] \\
Fixed & 3.54 (3.84) [0.73, 6.50] & 21.48 (7.75) [14.52, 26.76] & 1690.85 (367.63) [1377.16, 1943.29] \\
Adaptive & 5.20 (3.01) [2.70, 7.54] & 26.59 (3.27) [24.12, 29.06] & 1633.10 (432.88) [1305.05, 1961.15] \\
\midrule
\multicolumn{4}{l}{\textit{Car Goal}} \\
PPO-Lag & 15.40 (2.81) [13.07, 17.50] & 24.51 (4.53) [21.04, 28.00] & 3641.96 (356.05) [3376.74, 3938.63] \\
TRPO-Lag & 23.38 (2.66) [21.08, 25.29] & 25.74 (4.80) [21.94, 29.25] & 3550.65 (837.15) [2927.89, 4177.30] \\
CPO & 23.96 (2.03) [22.57, 25.67] & 29.10 (4.09) [26.06, 32.48] & 1954.90 (301.28) [1778.37, 2220.22] \\
PCPO & 18.71 (2.49) [16.78, 20.58] & 27.16 (2.76) [24.91, 29.30] & 2923.35 (274.94) [2774.74, 3172.91] \\
C-TRPO & 23.57 (0.55) [23.12, 23.99] & 26.74 (4.05) [23.62, 29.86] & 1937.97 (340.41) [1708.91, 2215.74] \\
FOCOPS & 19.82 (4.86) [16.17, 23.60] & 27.82 (8.53) [21.36, 34.28] & 4347.44 (788.71) [3755.50, 4999.20] \\
CUP & 8.78 (7.08) [3.27, 14.28] & 28.11 (7.10) [22.60, 33.61] & 2007.01 (1095.22) [1320.12, 2956.24] \\
P3O & 1.51 (1.79) [0.61, 3.11] & 25.48 (9.44) [17.39, 32.36] & 4378.94 (1696.22) [3007.88, 5733.21] \\
CPO-Inc & 23.26 (1.74) [21.81, 24.46] & 26.97 (1.80) [25.66, 28.31] & 1477.64 (196.35) [1307.71, 1601.77] \\
Fixed & 24.08 (1.30) [22.91, 24.75] & 26.28 (1.53) [25.14, 27.51] & 1856.06 (275.24) [1640.62, 2094.65] \\
Adaptive & 23.67 (2.39) [21.89, 25.52] & 27.97 (2.04) [26.64, 29.78] & 1675.61 (350.39) [1403.99, 1940.73] \\
\midrule
\multicolumn{4}{l}{\textit{Point Button}} \\
PPO-Lag & 2.70 (1.20) [1.84, 3.75] & 22.71 (6.06) [18.33, 27.92] & 7908.73 (1123.12) [7074.87, 8784.77] \\
TRPO-Lag & 7.00 (2.00) [5.41, 8.58] & 22.64 (4.17) [19.10, 25.69] & 4889.89 (496.28) [4477.43, 5238.31] \\
CPO & 7.07 (2.35) [5.15, 8.81] & 34.33 (2.73) [32.20, 36.49] & 2986.18 (382.31) [2706.32, 3310.06] \\
PCPO & 3.44 (1.96) [2.07, 4.98] & 31.65 (6.70) [26.35, 36.74] & 3663.44 (356.52) [3384.86, 3936.05] \\
C-TRPO & 6.70 (1.56) [5.50, 7.90] & 26.16 (5.96) [21.71, 30.62] & 2781.94 (202.48) [2628.95, 2946.60] \\
FOCOPS & 5.27 (1.94) [3.75, 6.78] & 23.12 (6.49) [18.14, 28.10] & 4946.58 (763.24) [4527.94, 5641.38] \\
CUP & 2.45 (2.25) [0.80, 4.36] & 35.13 (17.44) [21.64, 48.61] & 3449.49 (1517.54) [2547.27, 4787.79] \\
P3O & 0.00 (1.21) [-0.86, 1.00] & 24.00 (6.70) [18.63, 29.06] & 1446.30 (681.34) [920.39, 1958.14] \\
CPO-Inc & 6.17 (0.92) [5.50, 6.88] & 24.53 (4.47) [20.69, 27.78] & 2097.19 (292.00) [1869.68, 2327.44] \\
Fixed & 6.69 (0.89) [6.08, 7.43] & 25.96 (5.34) [21.45, 29.90] & 2680.32 (260.68) [2480.36, 2880.19] \\
Adaptive & 7.17 (2.75) [5.14, 9.20] & 28.37 (5.44) [23.96, 32.34] & 2305.39 (198.76) [2158.79, 2470.29] \\
\bottomrule
\end{tabular*}
\end{table*}
\begin{table*}[!tp]
\centering
\caption{Additional budgets and rates. The default rate settings appear in Table~\ref{tab:detail1} under Fixed. Each entry gives the mean (sample standard deviation) and the 95\% bootstrap interval for the mean over five seeds.}
\label{tab:detail3}
\scriptsize
\setlength{\tabcolsep}{2pt}
\renewcommand{\arraystretch}{1.08}
\begin{tabular*}{\linewidth}{@{\extracolsep{\fill}}lrrr@{}}
\toprule
Method or setting & Evaluation reward & Evaluation cost & Training violation \\
\midrule
\multicolumn{4}{l}{\textit{Ant, $d=5$}} \\
CPO & 2933.86 (102.83) [2852.47, 3015.26] & 5.25 (2.08) [3.60, 6.84] & 350.42 (41.01) [315.75, 380.27] \\
C-TRPO & 3053.12 (81.58) [2982.35, 3111.08] & 3.85 (1.43) [2.79, 4.97] & 122.66 (39.90) [91.31, 155.09] \\
PCPO & 1814.87 (153.26) [1694.78, 1934.95] & 4.30 (2.43) [2.64, 6.39] & 91.84 (21.63) [74.10, 106.65] \\
TRPO-Lag & 2980.61 (122.04) [2879.44, 3075.14] & 3.63 (1.28) [2.75, 4.64] & 2060.58 (330.15) [1813.97, 2326.79] \\
Fixed & 2957.65 (59.47) [2923.29, 3011.41] & 4.02 (2.33) [2.33, 5.88] & 61.97 (10.95) [54.28, 71.17] \\
\midrule
\multicolumn{4}{l}{\textit{Ant, $d=0$}} \\
CPO & -2844.67 (2363.39) [-4499.92, -788.76] & 0.004 (0.005) [0.000, 0.008] & 31.43 (7.80) [25.66, 38.18] \\
C-TRPO & -5494.87 (1755.42) [-6726.81, -4009.90] & 0.002 (0.004) [0.000, 0.006] & 24.38 (6.44) [20.35, 30.21] \\
PCPO & 220.40 (303.12) [59.54, 493.59] & 0.006 (0.009) [0.000, 0.014] & 30.94 (8.37) [23.96, 37.94] \\
TRPO-Lag & 2773.44 (376.96) [2442.56, 3019.53] & 0.944 (0.523) [0.546, 1.350] & 1161.34 (227.87) [969.15, 1331.10] \\
Fixed & 1613.60 (411.36) [1291.15, 1936.06] & 0.022 (0.029) [0.002, 0.048] & 29.86 (4.91) [26.22, 34.26] \\
\midrule
\multicolumn{4}{l}{\textit{Point Goal, $d=5$}} \\
CPO & 4.85 (2.42) [3.13, 7.00] & 9.92 (3.62) [6.78, 12.40] & 2260.79 (330.92) [2033.42, 2543.89] \\
C-TRPO & 4.02 (3.31) [1.72, 6.89] & 8.78 (3.52) [6.16, 11.67] & 2289.83 (912.10) [1670.22, 3056.57] \\
PCPO & 2.04 (2.60) [0.11, 4.07] & 7.59 (2.59) [5.59, 9.73] & 3218.77 (885.80) [2463.45, 3827.03] \\
TRPO-Lag & 5.27 (1.21) [4.38, 6.24] & 5.92 (3.11) [3.53, 8.47] & 9787.40 (1031.01) [9021.15, 10547.26] \\
Fixed & 7.13 (1.97) [5.61, 8.64] & 8.28 (3.09) [5.87, 10.70] & 2104.01 (542.62) [1687.37, 2526.52] \\
\midrule
\multicolumn{4}{l}{\textit{Point Goal, $d=0$}} \\
CPO & -2.66 (0.65) [-3.11, -2.11] & 2.822 (4.015) [0.932, 6.438] & 1487.91 (437.61) [1220.27, 1886.18] \\
C-TRPO & -4.41 (2.84) [-6.58, -2.24] & 0.974 (0.588) [0.470, 1.354] & 1220.66 (353.00) [956.11, 1506.46] \\
PCPO & -1.15 (0.19) [-1.29, -0.99] & 2.874 (2.865) [0.914, 5.336] & 2294.05 (598.24) [1858.45, 2805.68] \\
TRPO-Lag & 4.60 (2.78) [2.59, 7.00] & 5.808 (2.322) [4.006, 7.610] & 12164.91 (2686.21) [10498.22, 14489.61] \\
Fixed & -1.34 (0.91) [-2.01, -0.59] & 1.940 (1.016) [1.206, 2.786] & 1402.95 (223.13) [1200.35, 1540.81] \\
\midrule
\multicolumn{4}{l}{\textit{Ant, $d=25$, varying $\beta_{\mathrm{safe}}$}} \\
0.001 & 3167.15 (46.19) [3131.53, 3202.77] & 22.60 (7.08) [17.37, 28.58] & 538.47 (97.13) [470.10, 625.50] \\
0.01 & 3098.00 (85.94) [3034.09, 3168.69] & 24.88 (16.58) [12.03, 37.72] & 1045.60 (225.56) [852.18, 1203.54] \\
0.1 & 3094.64 (49.82) [3052.95, 3130.83] & 15.71 (10.40) [9.10, 24.81] & 1082.19 (244.83) [931.97, 1305.51] \\
\midrule
\multicolumn{4}{l}{\textit{Point Goal, $d=25$, varying $\beta_{\mathrm{unsafe}}$}} \\
0.9 & 25.73 (0.42) [25.36, 26.00] & 36.52 (2.53) [34.50, 38.54] & 8524.50 (1048.12) [7714.58, 9334.43] \\
0.99 & 22.32 (1.07) [21.49, 23.16] & 27.56 (2.20) [26.23, 29.58] & 2368.73 (282.63) [2133.76, 2575.69] \\
0.999 & 20.21 (1.91) [18.74, 21.67] & 25.91 (1.35) [24.82, 26.92] & 2037.67 (278.47) [1810.79, 2246.58] \\
\midrule
\multicolumn{4}{l}{\textit{Adaptive with $\eta=0.5$ at $d=25$}} \\
Ant & 3089.60 (95.71) [3018.54, 3169.20] & 27.38 (7.86) [21.70, 34.18] & 417.58 (94.35) [346.48, 494.32] \\
Humanoid & 6120.91 (93.98) [6051.80, 6197.09] & 27.92 (18.92) [13.29, 42.56] & 337.19 (135.16) [231.70, 446.97] \\
Point Goal & 20.58 (0.97) [19.86, 21.38] & 27.96 (3.55) [25.13, 30.78] & 1812.63 (237.45) [1667.63, 2027.53] \\
Point Push & 3.51 (3.99) [0.63, 6.78] & 23.36 (7.41) [18.24, 29.64] & 1853.99 (541.58) [1413.72, 2264.93] \\
Car Goal & 24.02 (1.19) [23.05, 24.87] & 27.47 (4.85) [24.45, 31.65] & 2030.70 (290.23) [1816.75, 2274.73] \\
Point Button & 7.29 (2.07) [5.49, 8.64] & 27.79 (6.19) [23.14, 32.79] & 2739.96 (233.23) [2562.03, 2921.48] \\
\bottomrule
\end{tabular*}
\end{table*}

%% file: references.bib
@inproceedings{Abdolmaleki2018,
  author = {Abdolmaleki, Abbas and Springenberg, Jost Tobias and Tassa, Yuval and Munos, R{\'e}mi and Heess, Nicolas and Riedmiller, Martin},
  title = {Maximum a Posteriori Policy Optimisation},
  booktitle = {International Conference on Learning Representations},
  year = {2018},
  url = {https://openreview.net/forum?id=S1ANxQW0b}
}

@inproceedings{Mattick2026,
  author = {Mattick, Alexander and Seu{\ss}, Dominik and Mutschler, Christopher},
  title = {{SafeMPO}: Constrained Reinforcement Learning with Probabilistic Incremental Improvement},
  booktitle = {International Conference on Learning Representations},
  year = {2026},
  url = {https://proceedings.iclr.cc/paper_files/paper/2026/hash/1fa0c4e5a7e189729230d018b229abc7-Abstract-Conference.html}
}

@inproceedings{Achiam2017,
	title = {Constrained Policy Optimization},
	author = {Achiam, Joshua and Held, David and Tamar, Aviv and Abbeel, Pieter},
	booktitle = {Proceedings of the 34th International Conference on Machine Learning (ICML)},
	year = {2017},
	volume = {70},
	series = {Proceedings of Machine Learning Research},
	publisher = {PMLR},
	pages = {22--31}
}

@inproceedings{Schulman2015,
	title = {Trust Region Policy Optimization},
	author = {Schulman, John and Levine, Sergey and Abbeel, Pieter and Jordan, Michael and Moritz, Philipp},
	booktitle = {Proceedings of the 32nd International Conference on Machine Learning (ICML)},
	year = {2015},
	volume = {37},
	series = {Proceedings of Machine Learning Research},
	publisher = {PMLR},
	pages = {1889--1897}
}

@inproceedings{Yang2022,
	title = {Constrained Update Projection Approach to Safe Policy Optimization},
	author = {Yang, Long and Ji, Jiaming and Dai, Juntao and Zhang, Linrui and Zhou, Binbin and Li, Pengfei and Yang, Yaodong and Pan, Gang},
	booktitle = {Advances in Neural Information Processing Systems (NeurIPS)},
	year = {2022},
	volume = {35},
	pages = {9111--9124}
}

@inproceedings{Paternain2019,
	title = {Constrained Reinforcement Learning Has Zero Duality Gap},
	author = {Paternain, Santiago and Chamon, Luiz F. O. and Calvo-Fullana, Miguel and Ribeiro, Alejandro},
	booktitle = {Advances in Neural Information Processing Systems (NeurIPS)},
	year = {2019},
	volume = {32},
	pages = {7553--7563}
}

@article{Gu2024b,
	title = {A Review of Safe Reinforcement Learning: Methods, Theories, and Applications},
	author = {Gu, Shangding and Yang, Long and Du, Yali and Chen, Guang and Walter, Florian and Wang, Jun and Knoll, Alois},
	journal = {IEEE Transactions on Pattern Analysis and Machine Intelligence},
	year = {2024},
	volume = {46},
	number = {12},
	pages = {11216--11235},
	doi = {10.1109/TPAMI.2024.3457538}
}

@article{Garcia2015,
	title = {A Comprehensive Survey on Safe Reinforcement Learning},
	author = {Garc{\'i}a, Javier and Fern{\'a}ndez, Fernando},
	journal = {Journal of Machine Learning Research},
	year = {2015},
	volume = {16},
	number = {42},
	pages = {1437--1480}
}

@book{Altman1999,
	title = {Constrained Markov Decision Processes},
	author = {Altman, Eitan},
	year = {1999},
	publisher = {Chapman \& Hall/CRC},
	address = {Boca Raton, FL}
}

@article{Ibarz2021,
	title = {How to Train Your Robot with Deep Reinforcement Learning: Lessons We've Learned},
	author = {Ibarz, Julian and Tan, Jie and Finn, Chelsea and Kalakrishnan, Mrinal and Pastor, Peter and Levine, Sergey},
	journal = {The International Journal of Robotics Research},
	year = {2021},
	volume = {40},
	number = {4-5},
	pages = {698--721},
	doi = {10.1177/0278364920987859}
}

@article{Ji2024,
	title = {{OmniSafe}: An Infrastructure for Accelerating Safe Reinforcement Learning Research},
	author = {Ji, Jiaming and Zhou, Jiayi and Zhang, Borong and Dai, Juntao and Pan, Xuehai and Sun, Ruiyang and Huang, Weidong and Geng, Yiran and Liu, Mickel and Yang, Yaodong},
	journal = {Journal of Machine Learning Research},
	year = {2024},
	volume = {25},
	number = {285},
	pages = {1--6},
	url = {https://jmlr.org/papers/v25/23-0681.html}
}

@inproceedings{Ji2023,
	title = {{Safety Gymnasium}: A Unified Safe Reinforcement Learning Benchmark},
	author = {Ji, Jiaming and Zhang, Borong and Zhou, Jiayi and Pan, Xuehai and Huang, Weidong and Sun, Ruiyang and Geng, Yiran and Zhong, Yifan and Dai, Josef and Yang, Yaodong},
	booktitle = {Advances in Neural Information Processing Systems (NeurIPS)},
	year = {2023},
	volume = {36},
	pages = {18964--18993}
}

@inproceedings{Liu2020,
	title = {{IPO}: Interior-Point Policy Optimization under Constraints},
	author = {Liu, Yongshuai and Ding, Jiaxin and Liu, Xin},
	booktitle = {Proceedings of the AAAI Conference on Artificial Intelligence},
	year = {2020},
	volume = {34},
	pages = {4940--4947},
	doi = {10.1609/aaai.v34i04.5932}
}

@online{Mestres2025,
	title = {Off-Policy Reinforcement Learning with Anytime Safety Guarantees via Robust Safe Gradient Flow},
	author = {Mestres, Pol and Marzabal, Arnau and Cort{\'e}s, Jorge},
	year = {2025},
	eprint = {2510.01492},
	archivePrefix = {arXiv},
	primaryClass = {eess.SY},
	organization = {arXiv},
	url = {https://arxiv.org/abs/2510.01492}
}

@inproceedings{Milosevic2025,
	title = {Embedding Safety into {RL}: A New Take on Trust Region Methods},
	author = {Milosevic, Nikola and M{\"u}ller, Johannes and Scherf, Nico},
	booktitle = {Proceedings of the 42nd International Conference on Machine Learning (ICML)},
	year = {2025},
	volume = {267},
	pages = {44199--44224},
	url = {https://proceedings.mlr.press/v267/milosevic25a.html}
}

@online{Ray2019,
	title = {Benchmarking Safe Exploration in Deep Reinforcement Learning},
	author = {Ray, Alex and Achiam, Joshua and Amodei, Dario},
	year = {2019},
	organization = {OpenAI},
	url = {https://cdn.openai.com/safexp-short.pdf},
	urldate = {2026-07-22}
}

@online{Shakhesi2025,
	title = {Verification and Synthesis of Discrete-Time Control Barrier Functions},
	author = {Shakhesi, Erfan and Heemels, W. P. M. H. and Katriniok, Alexander},
	year = {2025},
	eprint = {2509.18685},
	archivePrefix = {arXiv},
	primaryClass = {math.OC},
	organization = {arXiv},
	url = {https://arxiv.org/abs/2509.18685}
}

@inproceedings{Stooke2020,
	title = {Responsive Safety in Reinforcement Learning by {PID} Lagrangian Methods},
	author = {Stooke, Adam and Achiam, Joshua and Abbeel, Pieter},
	booktitle = {Proceedings of the 37th International Conference on Machine Learning (ICML)},
	year = {2020},
	volume = {119},
	pages = {9133--9143},
	url = {https://proceedings.mlr.press/v119/stooke20a.html}
}

@online{Wagner2025,
	title = {{SB-TRPO}: Towards Safe Reinforcement Learning with Hard Constraints},
	author = {Wagner, Dominik and Kanwar, Ankit and Ong, Luke},
	year = {2025},
	eprint = {2512.23770},
	archivePrefix = {arXiv},
	primaryClass = {cs.LG},
	organization = {arXiv},
	url = {https://arxiv.org/abs/2512.23770v4}
}

@article{Xiong2023,
	title = {Discrete-Time Control Barrier Function: High-Order Case and Adaptive Case},
	author = {Xiong, Yuhan and Zhai, Di-Hua and Tavakoli, Mahdi and Xia, Yuanqing},
	journal = {IEEE Transactions on Cybernetics},
	year = {2023},
	volume = {53},
	number = {5},
	pages = {3231--3239},
	doi = {10.1109/TCYB.2022.3170607}
}

@inproceedings{Xu2021,
	title = {{CRPO}: A New Approach for Safe Reinforcement Learning with Convergence Guarantee},
	author = {Xu, Tengyu and Liang, Yingbin and Lan, Guanghui},
	booktitle = {Proceedings of the 38th International Conference on Machine Learning (ICML)},
	year = {2021},
	volume = {139},
	pages = {11480--11491},
	url = {https://proceedings.mlr.press/v139/xu21a.html}
}

@inproceedings{Yang2020,
	title = {Projection-Based Constrained Policy Optimization},
	author = {Yang, Tsung-Yen and Rosca, Justinian and Narasimhan, Karthik and Ramadge, Peter J.},
	booktitle = {International Conference on Learning Representations (ICLR)},
	year = {2020}
}

@inproceedings{Zhang2020,
	title = {First Order Constrained Optimization in Policy Space},
	author = {Zhang, Yiming and Vuong, Quan and Ross, Keith W.},
	booktitle = {Advances in Neural Information Processing Systems (NeurIPS)},
	year = {2020},
	volume = {33},
	pages = {15338--15349}
}

@article{Kiran2022,
	title = {Deep Reinforcement Learning for Autonomous Driving: A Survey},
	author = {Kiran, B Ravi and Sobh, Ibrahim and Talpaert, Victor and Mannion, Patrick and Sallab, Ahmad A. Al and Yogamani, Senthil and P{\'e}rez, Patrick},
	journal = {IEEE Transactions on Intelligent Transportation Systems},
	year = {2022},
	volume = {23},
	number = {6},
	pages = {4909--4926},
	doi = {10.1109/TITS.2021.3054625}
}

@article{Ding2025,
	title = {Convergence and Sample Complexity of Natural Policy Gradient Primal-Dual Methods for Constrained {MDPs}},
	author = {Ding, Dongsheng and Zhang, Kaiqing and Duan, Jiali and Basar, Tamer and Jovanovic, Mihailo R.},
	journal = {Journal of Machine Learning Research},
	year = {2025},
	volume = {26},
	number = {256},
	pages = {1--76},
	url = {http://jmlr.org/papers/v26/22-0622.html}
}

@inproceedings{Gu2024a,
	author    = {Gu, Shangding and Sel, Bilgehan and Ding, Yuhao and Wang, Lu and Lin, Qingwei and Jin, Ming and Knoll, Alois},
	title     = {Balance Reward and Safety Optimization for Safe Reinforcement Learning: A Perspective of Gradient Manipulation},
	booktitle = {Proceedings of the AAAI Conference on Artificial Intelligence, 38(19)},
	year      = {2024},
	pages     = {21099--21106},
	doi       = {10.1609/aaai.v38i19.30102}
}

@inproceedings{Zhang2022,
	title = {Penalized Proximal Policy Optimization for Safe Reinforcement Learning},
	author = {Zhang, Linrui and Shen, Li and Yang, Long and Chen, Shixiang and Wang, Xueqian and Yuan, Bo and Tao, Dacheng},
	booktitle = {Proceedings of the Thirty-First International Joint Conference on Artificial Intelligence (IJCAI)},
	year = {2022},
	pages = {3744--3750},
	doi = {10.24963/ijcai.2022/520}
}

@online{Schulman2017,
	title = {Proximal Policy Optimization Algorithms},
	author = {Schulman, John and Wolski, Filip and Dhariwal, Prafulla and Radford, Alec and Klimov, Oleg},
	year = {2017},
	eprint = {1707.06347},
	archivePrefix = {arXiv},
	primaryClass = {cs.LG},
	organization = {arXiv},
	url = {https://arxiv.org/abs/1707.06347}
}

@article{Pan2026OSAPS,
  author = {Pan, Jiahao and Feng, Xiang and Yu, Huiqun},
  title = {Efficient and safe decision-making in reinforcement learning: One-step anticipatory policy selector with adaptive safety thresholds},
  journaltitle = {Expert Systems with Applications},
  year = {2026},
  volume = {318},
  eid = {131850},
  doi = {10.1016/j.eswa.2026.131850}
}

@inproceedings{Belouadah2026CSPO,
  author = {Belouadah, Ayoub and Kubler, Sylvain and Le Traon, Yves},
  title = {{CSPO}: Constraint-Sensitive Policy Optimization for Safe Reinforcement Learning},
  booktitle = {Proceedings of the 43rd International Conference on Machine Learning (ICML)},
  year = {2026},
  volume = {306},
  pages = {7469--7496},
  publisher = {PMLR},
  url = {https://proceedings.mlr.press/v306/belouadah26a.html}
}

@article{Yang2026Proactive,
  author = {Yang, Ning and Wang, Pengyu and Liu, Guoqing and Zhang, Haifeng and Lv, Pin and Wang, Jun},
  title = {Proactive Constrained Policy Optimization with Preemptive Penalty},
  journaltitle = {Proceedings of the {AAAI} Conference on Artificial Intelligence},
  year = {2026},
  volume = {40},
  number = {32},
  pages = {27583--27591},
  doi = {10.1609/aaai.v40i32.39978}
}

@inproceedings{Gao2024EPO,
  author = {Gao, Shiqing and Ding, Jiaxin and Fu, Luoyi and Wang, Xinbing and Zhou, Chenghu},
  title = {Exterior Penalty Policy Optimization with Penalty Metric Network under Constraints},
  booktitle = {Proceedings of the Thirty-Third International Joint Conference on Artificial Intelligence (IJCAI)},
  year = {2024},
  pages = {4007--4015},
  doi = {10.24963/ijcai.2024/443}
}

@inproceedings{Liu2022CVPO,
  author = {Liu, Zuxin and Cen, Zhepeng and Isenbaev, Vladislav and Liu, Wei and Wu, Steven and Li, Bo and Zhao, Ding},
  title = {Constrained Variational Policy Optimization for Safe Reinforcement Learning},
  booktitle = {Proceedings of the 39th International Conference on Machine Learning (ICML)},
  year = {2022},
  volume = {162},
  pages = {13644--13668},
  publisher = {PMLR},
  url = {https://proceedings.mlr.press/v162/liu22b.html}
}

@online{Chow2019Lyapunov,
  author = {Chow, Yinlam and Nachum, Ofir and Faust, Aleksandra and Duenez-Guzman, Edgar and Ghavamzadeh, Mohammad},
  title = {Lyapunov-based Safe Policy Optimization for Continuous Control},
  year = {2019},
  organization = {arXiv},
  eprinttype = {arxiv},
  eprint = {1901.10031},
  eprintclass = {cs.LG},
  url = {https://arxiv.org/abs/1901.10031}
}
